\documentclass[journal]{IEEEtran}
\newcommand{\sysname}{NAJD}
\newcommand{\paperauthors}{Jumana Alsubhi,
Ahmed Alhusayni, Abdulrahman Gharawi,\\
Israa Hamdine, Ibrahim Aldailami, and Ahmad Shabana}
\newcommand{\affiliation}{
    \textit{Naseej Innovation Lab,}
    \textit{Naseej Technical Company,}
    Riyadh, Saudi Arabia\\
    \texttt{\{Jumana.Alsubhi, Ahmad.Alhusainy, A.Gharawi,}\\
    \texttt{Israa.Hamdin, ebrahim.aldailami, ashabana\}@naseej.com}
}

\usepackage[T1]{fontenc}
\usepackage[utf8]{inputenc}
\usepackage{amsmath,amssymb,bm}
\usepackage{cite}
\usepackage{booktabs,tabularx}
\usepackage{graphicx}
\usepackage{xcolor}
\usepackage[caption=false,font=footnotesize]{subfig}
\usepackage{xurl}
\usepackage[colorlinks=true,linkcolor=blue!50!black,citecolor=blue!50!black,urlcolor=blue!50!black]{hyperref}
\usepackage[capitalise,noabbrev]{cleveref}
\crefname{figure}{Fig.}{Figs.}
\Crefname{figure}{Fig.}{Figs.}
\crefformat{equation}{(#2#1#3)}
\Crefformat{equation}{Equation~(#2#1#3)}
\crefrangeformat{equation}{(#3#1#4)--(#5#2#6)}

\newcommand{\inputfig}[1]{\includegraphics{figures/#1.pdf}}
\newcommand{\tablenote}[1]{\par\vspace{3pt}\begin{minipage}{\linewidth}\footnotesize #1\end{minipage}}

\makeatletter
\newcommand{\arentry}[2]{\expandafter\def\csname ar@\detokenize{#1}\endcsname{#2}}
\arentry{إ أ آ ٱ}{1}
\arentry{ا}{2}
\arentry{ى}{3}
\arentry{ي}{4}
\arentry{ة}{5}
\arentry{ه}{6}
\arentry{ؤ}{7}
\arentry{ئ}{8}
\arentry{و}{9}
\arentry{ظ}{10}
\arentry{ض}{11}
\arentry{غ}{12}
\arentry{ط}{13}
\arentry{غ ح ط ه ك ذ ق ض ص}{14}
\arentry{ق}{15}
\arentry{ك}{16}
\arentry{ص}{17}
\arentry{ب}{18}
\arentry{ن}{19}
\arentry{ح}{20}
\arentry{ل}{21}
\arentry{س}{22}
\arentry{ف}{23}
\arentry{د}{24}
\arentry{م}{25}
\arentry{ر}{26}
\arentry{ت}{27}
\arentry{خ}{28}
\arentry{ش}{29}
\arentry{ع}{30}
\arentry{ز}{31}
\arentry{ذ}{32}
\arentry{ج}{33}
\arentry{ث}{34}

\DeclareRobustCommand{\ar}[1]{\raisebox{-0.45em}[0.75em][0.3em]{\includegraphics[height=1.6em,
  page=\csname ar@\detokenize{#1}\endcsname]{figures/arabic.pdf}}}
\makeatother

\newcommand{\lfm}{LFM3-Audio-2B}
\newcommand{\abrq}{Ara-BEST-RQ}
\newcommand{\codec}{LiquidCodec}
\newcommand{\lfmrev}{2d6c1f99c129b3ef07a8d168bc0ff08e2bdb93f1}
\newcommand{\vocab}{\mathcal{V}}
\newcommand{\afr}{\mathbf{a}}
\newcommand{\thetaR}{\theta_{R}}
\newcommand{\thetaS}{\theta_{S}}
\newcommand{\phiH}{\phi}
\newcommand{\pitheta}{\pi_{\theta}}
\newcommand{\piref}{\pi_{\mathrm{ref}}}
\newcommand{\Wtext}{W_{\text{text}}}
\newcommand{\Waudio}{W_{\text{audio}}}
\newcommand{\nAdapter}{7.67M}
\newcommand{\nRespLora}{16.47M}
\newcommand{\nTalkerLora}{16.47M}
\newcommand{\nAudioHead}{83.9M}

\hypersetup{
  pdftitle={\sysname: An End-to-End Spoken Assistant for Gulf Arabic with a Focus on Najdi},
  pdfauthor={\paperauthors},
  pdfkeywords={Gulf Arabic, Najdi, spoken assistant, audio language model, low-rank adaptation, speech recognition, speech synthesis, preference optimisation}}

\title{\sysname{}: A Parameter-Efficient End-to-End Speech-to-Speech Assistant for Gulf Arabic \\ with a Focus on Najdi}
\author{\paperauthors\\
\affiliation\thanks{The authors are with \affiliation.}}
\begin{document}
\maketitle

\begin{abstract}
End-to-end spoken language models have demonstrated significant advances in speech understanding and generation. However, Gulf Arabic dialects remain underrepresented in existing research. We introduce \sysname{} (Najdi Audio for Joint Dialogue), a parameter-efficient end-to-end speech-to-speech assistant for Gulf Arabic, with a particular focus on Najdi, the dialect of central Saudi Arabia. It extends a released
two-billion-parameter audio language model to listen to a question, answer it in Najdi text and speak the answer, while
its language model stays frozen. Listening and answering train only 24.1M parameters, about 1.4\% of the size of the
language model. The voice is trained separately and switched on only after the answer is written, so it leaves the text
unchanged. A frozen Arabic self-supervised encoder with a small adapter, together with a low-rank adapter on the frozen
language model and more training speech, lowers the character error rate (CER) on held-out Najdi speech from 64.0\% to
7.7\%, the second-lowest of the six systems tested. After training on synthetic conversations, the share of replies that
only repeat the question falls from 85\% to at most 2\%. The talker reads held-out texts with a CER of 3.5\% by our
listening model and 4.1\% by Whisper large-v3. We also show why standard preference optimisation fails on a small talker, and present a
guarded version whose CER is about 5 points lower than that of the standard version. On 500 spoken Najdi questions, the
system answers 26.6\% correctly, against 1.2\% for the released model, and two native speakers rate the clarity of 30
spoken answers 3.7 out of 5.
\end{abstract}


\section{Introduction}\label{sec:intro}
\IEEEPARstart{S}{poken} assistants have long been cascades, in which a speech recogniser, a language model and a synthesiser run one after
the other. Recent systems replace this chain with a single audio language model or with a language model joined closely to
a speech decoder~\cite{defossez2024moshi,zeng2024glm4voice,xie2024miniomni,fang2025llamaomni,xu2025qwen25omni}. Most of
this progress concerns English and Mandarin. For Arabic, speech language models now cover recognition, translation and
spoken question answering~\cite{octopus2025,nuha2026}, and an end-to-end assistant has been adapted to Modern Standard
Arabic (MSA)~\cite{mansour2026freezeomnimsa}. MSA is the language of news and formal writing, whereas people speak a
regional dialect at home and at work, and a spoken assistant that serves them has to understand that dialect and reply in
it.

This paper brings such an assistant to Gulf Arabic. We use Gulf Arabic in its broad sense, for the related dialects of the
Arabian Peninsula that include Najdi. The listening model is trained on Najdi and other Gulf speech, and the answers, the
voice and the main evaluation focus on Najdi. Najdi is the dialect of central Saudi Arabia, and transcribed speech for it is limited. The main public source, SADA~\cite{alharbi2024sada}, holds 668\,h of Saudi
television in several dialects, with transcripts of uneven quality, and to our knowledge there is no public corpus of
spoken Najdi conversations with an assistant. SADA uses the label Khaliji in a narrower sense, for Gulf speech other than
Najdi, and our tables keep its labels. A general model does not fill the gap, since the audio language model that
we start from transcribes Najdi with a character error rate (CER) of 64.0\%. An assistant for everyday use should also be
small, which leaves little room to add a dialect without harming what the model already knows. To the best of our knowledge, \sysname{} is among the first
parameter-efficient speech-to-speech assistants specifically
adapted to Najdi Arabic using a shared frozen language-model
backbone.

\begin{figure}[!t]
  \centering
  \inputfig{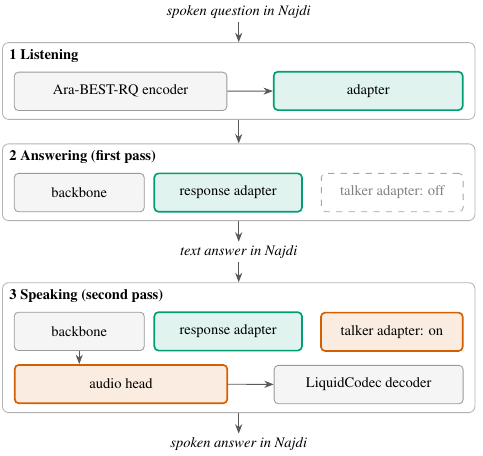}
  \caption{\sysname{} at a glance. The backbone is frozen and used twice, first to write the answer and then to speak it.
  Green parts are trained for listening and answering, vermilion parts for speaking, and grey parts keep their released
  weights. The talker adapter works as a switch, off while the answer is written and on while it is spoken.}
  \label{fig:overview}
\end{figure}

We present \sysname{}, a spoken assistant built on \lfm{}~\cite{liquid2026lfm3}, an audio language model of about two
billion parameters. The language model of \lfm{}, which we call the backbone, is never retrained. Instead, each new
capability is held in its own small set of parameters, as \cref{fig:overview} shows. A listening path turns the spoken
question into vectors that the backbone can read, a low-rank adapter~\cite{hu2022lora} on the frozen backbone writes a
short answer in Najdi, and a second low-rank adapter, together with a retrained audio head, speaks that answer in a second
pass. Listening and answering together train only 24.1M parameters, about 1.4\% of the size of the backbone, and the total
with the talker is 124.5M. The adapter for speaking is active only in the second pass. The text of the answer is therefore
computed by the same weights with and without speech, and training the voice cannot disturb listening or answering.

The first step is a study of listening, which asks which component limits a speech language model on Najdi and how little
of the model has to change. A probe of eight frozen speech encoders ranks the model's own encoder last, with a median CER
of 31.4\%, and \abrq{}~\cite{abrq2026}, a self-supervised encoder pretrained on Arabic dialects, first, with 13.0\%. The
order holds inside the full system. With 10\,h of Najdi speech, adapting the model's own encoder gives a CER of 19.1\%,
and the frozen \abrq{} with an adapter of 7.67M parameters gives 12.2\%. A low-rank adapter on the frozen backbone, cleaned
television speech and two single-speaker sets then bring the final listening model to 7.7\%, the second-lowest CER of the
six systems that we tested on our Najdi split. General knowledge is preserved on the way, since the listening model trained
on SADA alone scores no lower than the released model on English and Arabic knowledge questions~\cite{hendrycks2021mmlu,koto2024arabicmmlu}.

Answering and speaking are learned from synthetic data. Training on synthetic Najdi conversations turns the listening
model, which repeats the question in 85\% of its replies, into an assistant that does so in at most 2\%, while its CER
rises by less than one point. The talker learns one voice from synthetic speech, of which about 47\,h were generated. It reads held-out texts with a CER of 3.5\% by our listening model and 4.1\% by Whisper large-v3, against 1.6\% by
both for the reference clips of the same texts, and it says the system's own answers with 2.3\% and 4.0\%. We also examine preference optimisation~\cite{rafailov2023dpo}, which is widely used to
refine synthesisers~\cite{tian2024preference,hussain2025align2speak}. We show why its standard form fails on a small
talker, and present a guarded version that avoids the failure, with a CER 5.0 points lower than the
standard round. On 500 spoken Najdi questions the system answers 26.6\% correctly, against 1.2\% for the
released model.

The paper makes three contributions.
\begin{enumerate}
  \item \emph{The system.} To the best of our knowledge,
\sysname{} is among the first parameter-efficient speech-to-speech
assistants specifically adapted to Najdi Arabic. Listening,
answering, and speaking are adapted through separate
trainable components on a shared frozen language-model
backbone, allowing speech generation to be introduced
without modifying the generated text response.
  \item \emph{The listening study.} We show that the audio encoder limits the model on Najdi, and that a frozen Arabic
  encoder, a small adapter, a low-rank adapter on the frozen backbone and more training speech lower the CER from 64.0\% to
  7.7\%. The study reports what each step contributes.
  \item \emph{The talker.} We train a talker only on synthetic speech. We also show why standard preference optimisation
  fails on a small talker, and present a guarded version that avoids the failure.
\end{enumerate}

We compare listening with five published recognisers, measure answering and understanding on held-out Najdi speech, score
the talker with two judges, test the answers to 500 Najdi questions, and have two raters judge the spoken answers.
\Cref{sec:related} reviews related work, \cref{sec:system,sec:data,sec:training} describe the system, its data and its
training, \cref{sec:eval} defines the evaluation, \cref{sec:results,sec:analysis} report and analyse the results, and
\cref{sec:discussion,sec:limitations,sec:conclusion} close the paper.

\section{Related Work}\label{sec:related}

\subsection{Arabic and Dialectal Speech Recognition}\label{sec:related-asr}
Arabic speech recognition has moved from Modern Standard Arabic (MSA) broadcast speech~\cite{ali2016mgb2} towards
the dialects, supported by multi-dialect resources such as MASC~\cite{alfetyani2023masc}, Casablanca~\cite{talafha2024casablanca} and the NADI shared tasks~\cite{nadi2026}. For Saudi Arabic, SADA~\cite{alharbi2024sada} offers several hundred hours of transcribed television speech, and its official test split has
become the common Saudi test bed, while Saudi ASWAT~\cite{alharbi2026aswat} is collecting spontaneous conversational
speech from regional varieties that include Najdi. Systems that perform well on these data range from multilingual
recognisers such as Whisper~\cite{radford2023whisper} to dedicated multi-dialect systems such as Jais-ASR~\cite{ifm2026jaisasr}, Qwen3-ASR~\cite{qwen3asr2026}, Cohere Transcribe Arabic~\cite{cohere2026transcribe},
NVIDIA's Arabic FastConformer~\cite{nvidia_fastconformer} and Sada-ASR~\cite{khaled2026sadaasr}, and studies of frozen encoders for Saudi speech~\cite{abdelkhalik2026gemma}. Their
published numbers are hard to compare, because papers use different test splits and normalise text differently before
scoring, which the Open Universal Arabic ASR Leaderboard addresses with shared evaluation code~\cite{wang2025leaderboard}. We therefore run five of these recognisers ourselves, namely Whisper large-v3, Jais-ASR,
Qwen3-ASR, Cohere Transcribe Arabic and the FastConformer, on the same clips as our listening model and score all of them under the same two normalisation protocols (\cref{sec:eval-metrics}).

\subsection{Arabic and Dialectal Speech Synthesis}\label{sec:related-tts}
Arabic speech synthesis has grown through larger and more automatically curated training sets.
Musleh et al.~\cite{musleh2026scaling} assemble about 4,000\,h of automatically processed recordings for voice-cloning models and
find that more data largely compensates for the absence of diacritics in the input text. For the dialects, Habibi~\cite{chen2026habibi} repurposes open recognition corpora as training data for many regional varieties, with a
curriculum that moves from MSA to dialectal speech, and synthesises a new speaker from a reference clip and its
transcript. Its benchmark has seven subsets, of which the Saudi one is drawn from the validation and test sets of SADA,
and it is evaluated both with recognisers and with listening tests by native speakers. NAMAA-Saudi-TTS-V2~\cite{namaa2026saudi} fine-tunes the Saudi checkpoint of Habibi on about 18\,h of Najdi and Saudi speech, but its model card
reports no formal evaluation. Real dialect speech remains scarce, and NileTTS~\cite{khamis2026niletts} instead builds
38\,h of synthetic Egyptian speech from text written by language models and fine-tunes XTTS v2 on it. Large
multilingual systems trained on far more data, such as Seed-TTS~\cite{anastassiou2024seedtts} and CosyVoice~3~\cite{du2025cosyvoice3}, are the usual reference points for synthesis from a short reference clip. Like NileTTS, our talker learns from synthetic speech,
but it does so in a single voice inside a spoken assistant, generating the codec frames of an audio language model
rather than running as a separate synthesiser, and it needs no reference recording at inference.

\subsection{Audio Language Models and End-to-End Spoken Assistants}\label{sec:related-sts}
End-to-end spoken assistants replace the cascade of recogniser, language model and synthesiser with models that read
and produce speech directly, and they fall into two broad designs. In the first, a separate speech decoder generates
speech from the hidden states of a language model, as in LLaMA-Omni~\cite{fang2025llamaomni}, LLaMA-Omni~2~\cite{fang2025llamaomni2}, which synthesises speech autoregressively while streaming, and Freeze-Omni~\cite{wang2025freezeomni}, which keeps the language model frozen; Qwen2.5-Omni~\cite{xu2025qwen25omni} follows a
related Thinker--Talker design, in which an autoregressive talker produces audio tokens from the hidden representations
of the language model. In the second design, one model generates both text and audio tokens. Moshi~\cite{defossez2024moshi} models its own speech and the user's as parallel streams for full-duplex dialogue and
predicts time-aligned text before the audio, GLM-4-Voice~\cite{zeng2024glm4voice} continues the pretraining of a text
model on speech and interleaved speech--text data, and Mini-Omni~\cite{xie2024miniomni} streams speech guided by its
own text output. \lfm{}~\cite{liquid2026lfm3}, our base model, also generates text and audio tokens with one backbone.
For Arabic, Octopus~\cite{octopus2025} and Nuha-Speech~\cite{nuha2026} build speech language models for recognition,
translation and spoken question answering, and Mansour et al.~\cite{mansour2026freezeomnimsa} adapt Freeze-Omni to MSA with about
2,100\,h of synthesised question--answer speech and compare it with a cascade. Sada-ASR was built for a
customer-service voice agent in several Arabic dialects, which is a cascade, chosen so that each speech stage can be
specialised to the dialects on its own~\cite{khaled2026sadaasr}. To the best of our knowledge, NAJD is among the first parameter-efficient speech-to-speech assistants for Gulf Arabic, with a particular focus on the Najdi dialect. Our system also differs in where speaking lives, since it is a low-rank adapter on the same backbone,
switched on only for a second pass, so that the text answer is identical with and without speech.

\subsection{Preference Optimisation for Speech Generation}\label{sec:related-po}
Direct preference optimisation~\cite{rafailov2023dpo} trains a policy on pairs of preferred and rejected outputs
without a separate reward model, and Pal et al.~\cite{pal2024smaug} show that it can lower the likelihood of the preferred
outputs as well, which their DPOP penalty prevents. In speech generation, preference methods are used to make
language-model-based synthesis clearer and more stable. SpeechAlign~\cite{zhang2024speechalign} contrasts real codec
tokens with generated ones and repeats the optimisation in rounds, Tian et al.~\cite{tian2024preference} apply DPO to a 1.15B
language-model-based synthesiser and report better intelligibility and speaker similarity, and Koel-TTS~\cite{hussain2025koel} ranks its outputs with speech recognition and speaker verification models. Closest to our test,
Align2Speak~\cite{hussain2025align2speak} adapts a multilingual synthesiser to low-resource languages with online
preference optimisation (GRPO), rewarded by recognition, speaker verification and audio quality models, and reports
gains over fine-tuning alone. Large systems use
related post-training, such as reinforcement learning with error-rate and similarity rewards in Seed-TTS~\cite{anastassiou2024seedtts} and a differentiable reward model in CosyVoice~3~\cite{du2025cosyvoice3}. We follow
these works in using recognisers as judges and, in the round on the final voice, add a second recogniser that must agree on every
pair. We also show why the standard form of the method fails on a small talker trained on few pairs, and how to guard it.

\subsection{Evaluation of Spoken Assistants}\label{sec:related-eval}
The evaluation of synthetic speech has converged on recogniser error rates, speaker similarity, and
listening tests. Seed-TTS~\cite{anastassiou2024seedtts} reports error rate and similarity both for its output and for
real recordings of the same test sentences, which makes the distance to real speech visible. Speaker similarity is commonly computed from the embeddings of
WavLM-based verification models~\cite{chen2022wavlm}. Dialect work follows the same pattern, and Habibi scores Arabic dialects with recognisers and native
listeners~\cite{chen2026habibi}. Spoken assistants are
evaluated on the quality of their answers as well. VoiceBench~\cite{chen2024voicebench} tests voice assistants on
spoken instructions in real and synthetic speech that varies in speaker, environment and content, open answers are
commonly scored by language-model judges~\cite{zheng2023judging}, and knowledge is measured with MMLU~\cite{hendrycks2021mmlu}, ArabicMMLU~\cite{koto2024arabicmmlu} and DialectalArabicMMLU~\cite{altakrori2026dialectalmmlu}, whose questions were translated by hand into five dialects, Saudi among them. For Arabic dialects, the NADI 2026 shared task~\cite{nadi2026} covers speech recognition, dialect identification,
synthesis, spoken language translation and spoken language understanding as separate tasks. Our evaluation follows one assistant through all of its stages. It measures listening, answering, speaking and the complete exchange with
fixed test sets and named judges, and it relates the talker to reference clips of the same texts.

\section{System}\label{sec:system}

\lfm{}~\cite{liquid2026lfm3} is a released audio language model of about two billion parameters that reads and
generates both text tokens and audio tokens.\footnote{\raggedright Hugging Face revision \texttt{\lfmrev}.} It
consists of an audio encoder with a projector, a language model that we call the backbone, an audio head that turns
the backbone's hidden states into audio tokens, and a codec that turns audio tokens into a waveform. \sysname{} adds
three capabilities to this model in the order in which a request passes through the system, namely listening to a
spoken question, answering it in Najdi text, and speaking the answer. Each capability is held in its own set of
trainable parameters, and the weights of the backbone are never updated. The listening path replaces the model's own
audio encoder with a frozen Arabic self-supervised encoder and a small adapter, a response adapter on the backbone
learns to transcribe and then to answer briefly in Najdi, and a talker adapter, together with a retrained audio head,
turns the finished answer into speech in a second pass of the backbone. Because the talker adapter is switched off
while the answer is written, adding speech output leaves the text of the answer unchanged, and this property is the
reason for the design. We call the system after listening training the listening model, after answer training the
answering model, and the talker adapter with the audio head the talker. \Cref{fig:internals} shows how the components act on a request, and \cref{tab:components} lists their sizes
and the stage in which each is trained.

\subsection{Base Model and Codec}\label{sec:system-base}
The backbone has 1,729M parameters and a hidden size of 2,048, and the released audio path consists of an encoder of
110M parameters and a projector of 5.8M. Speech output is represented by \codec{}, which encodes 24\,kHz audio as
frames of 80\,ms, that is 12.5 frames per second, each holding 12 codebook indices. The audio head, a depth decoder
with \nAudioHead{} parameters, predicts the 12 indices of a frame from the backbone's hidden state at that position in
three passes in the style of MaskGIT~\cite{chang2022maskgit}. Each predicted frame is fed back to the backbone as input
for the next one, and a clip ends when any of the codebooks samples the reserved end code. The codec decoder, which we
keep frozen, turns the frames into a waveform.

\subsection{Listening Path}\label{sec:system-listen}
As released, \lfm{} transcribes held-out Najdi speech of SADA with a character error rate (CER) of 64.0\%
(\cref{sec:results-listen}), so
the first question is whether its own
audio encoder can learn the dialect or must be replaced. We compared eight
frozen speech encoders with two probes trained on the same data, 600 Najdi and 600 MSA clips of SADA and 300 studio
recordings of Classical Arabic from ClArTTS~\cite{kulkarni2023clartts}, split by speaker. Probes of this kind, small models
trained on frozen features, are the usual way to compare the layers of self-supervised encoders~\cite{yang2021superb}. The words probe trains the same small CTC head, one bidirectional GRU layer trained for 4,000
steps, on the frozen features of each encoder and reports the median CER on 201 Najdi clips of unseen speakers, with
the layer chosen on development data. The dialect probe averages the features of each layer over time and trains a
simple classifier to tell Najdi from MSA, reporting balanced accuracy on 1,200 speaker-disjoint clips.

\begin{figure}[!t]
  \centering
  \inputfig{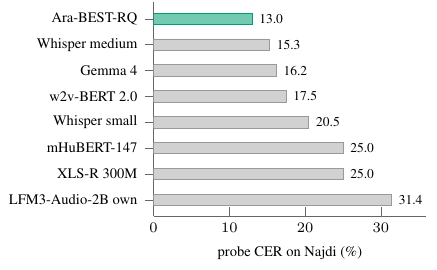}
  \caption{Encoder probe: median CER of the same small CTC head trained on the frozen features of each encoder, on
  Najdi clips of unseen speakers. \abrq{} gives the lowest CER and \lfm{}'s own encoder the highest.}
  \label{fig:probe}
\end{figure}

\abrq{}~\cite{abrq2026}, a 300M-parameter Conformer pretrained with BEST-RQ~\cite{chiu2022bestrq} on Arabic speech
from many dialects, gives the lowest probe CER, 13.0\%, against 15.3\% for the encoder of Whisper medium~\cite{radford2023whisper}, the next best, and 31.4\% for \lfm{}'s own encoder, the weakest of the eight
(\cref{fig:probe}). It also separates Najdi from MSA best, with a balanced accuracy of 0.871 against 0.853 for the next
best encoder and 0.752 for \lfm{}'s own. Of its 24 layers, layer 17 is the best on both probes, so the listening path
reads layer 17. Inside the full system, a learned mix of five layers gave a CER of 11.6\% in a single run with 10\,h of
speech, within the noise of layer 17 alone (\cref{sec:eval-noise}), so we keep the single layer. The probe serves to
rank the encoders, and the ranking holds inside the full system, where with 10\,h of Najdi training speech adapting \lfm{}'s own
encoder gives a CER of 19.1\% and the frozen \abrq{} with a new adapter gives 12.2\% (\cref{tab:devpath}). We therefore
replace the released encoder and projector with the frozen \abrq{}, whose layer-17 features are computed once and
stored, so that the encoder does not run during training.

\begin{figure}[!t]
  \centering
  \inputfig{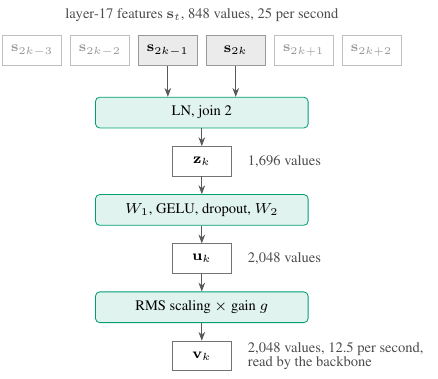}
  \caption{The adapter, with the symbols of \cref{eq:join,eq:mlp,eq:scale}. Every two neighbouring encoder frames become
  one vector $\mathbf{v}_k$ that the backbone reads in place of its own audio embedding.}
  \label{fig:adapter}
\end{figure}

The adapter turns the encoder frames into vectors that the backbone reads in place of its own audio embeddings. With
$\mathbf{s}_t \in \mathbb{R}^{848}$ the layer-17 feature of frame $t$, at 25 frames per second, it normalises each
frame, joins two neighbouring frames and maps the result through a two-layer network (\cref{fig:adapter}),
\begin{align}
  \mathbf{z}_k &= \big[\mathrm{LN}(\mathbf{s}_{2k-1});\, \mathrm{LN}(\mathbf{s}_{2k})\big] \in \mathbb{R}^{1696},
  \label{eq:join}\\
  \begin{split}
  \mathbf{u}_k &= W_2\, \mathrm{Dropout}\big(\mathrm{GELU}(W_1 \mathbf{z}_k + \mathbf{b}_1)\big)\\
               &\quad + \mathbf{b}_2 \in \mathbb{R}^{2048},
  \end{split} \label{eq:mlp}\\
  \mathbf{v}_k &= g \cdot \frac{\mathbf{u}_k}{\sqrt{\tfrac{1}{d} \lVert \mathbf{u}_k \rVert^2 + \epsilon}},
  \label{eq:scale}
\end{align}
where LN is layer normalisation, $W_1 \in \mathbb{R}^{2048 \times 1696}$, $W_2 \in \mathbb{R}^{2048 \times 2048}$, $d = 2{,}048$ is the hidden size
of the backbone, and $g$ is a learned scalar initialised to the average root mean square of the backbone's token
embeddings, so that the audio vectors start on the same scale as word vectors. The adapter has \nAdapter{} parameters
and produces 12.5 vectors per second, which take the place of the audio embeddings in the user turn of \lfm{}'s chat
template. Joining two frames halves the length of the input while keeping enough detail. Joining four frames, which
would halve it again, raised the CER from 12.2\% to 14.1\% in a single run with 10\,h of speech.

With the adapter alone, the backbone must read audio vectors that it has never seen. We therefore add a low-rank adapter on the frozen
backbone, a LoRA~\cite{hu2022lora} on all 153 of its linear layers, which replaces each frozen weight $W_0$ by $W_0 + \frac{\alpha}{r} B_R A_R$ with
low-rank matrices $B_R$ and $A_R$ of rank $r = 16$,
$\alpha = 32$ and dropout 0.05 (\nRespLora{} parameters). This LoRA is the response adapter, which the answering stage
later trains further (\cref{sec:system-answer}). The response adapter makes the model robust on
difficult speech. On the clips of the official SADA test with more than one speaker it lowers the CER from 42.8\% to
35.1\% (\cref{tab:response-adapter}). A LoRA of rank 64 brings no further gain,
and the adapter and the response adapter are trained together from the start, because freezing the adapter after an
adapter-only stage did not help (\cref{tab:other-setups}). \Cref{sec:training-listen} gives the training recipe and the data on
which these choices were made. The adapter is frozen from the answering stage onwards, so that the representation of the spoken
question is the same in every later stage.

\subsection{Answering Adapter}\label{sec:system-answer}
The answering model continues training the response adapter so that the system replies to a spoken question with a
short answer in Najdi instead of transcribing or repeating the question, while the adapter stays frozen
(\cref{sec:training-answer}). Since this stage changes only the response adapter, its effect on recognition can be
measured with the same listening path, and \cref{sec:results-answer} reports it.

\subsection{Speaking Adapter and Audio Head}\label{sec:system-speak}
Speech is produced in a second, separate pass of the backbone, in which a second LoRA, the talker adapter, is active
together with the response adapter. The talker adapter has rank 16 and $\alpha = 32$ on the same 153 layers
(\nTalkerLora{} parameters), and it is trained together with a copy of the audio head, of which all \nAudioHead{}
parameters are trained and which replaces the original in the final system. Both adapters act on the same frozen
weight matrices. For a backbone weight $W_0$, the first pass, which writes the answer, uses $\Wtext$, and the speaking
pass uses $\Waudio$:
\begin{equation}
  \begin{aligned}
    \Wtext  &= W_0 + \tfrac{\alpha}{r} B_R A_R,\\
    \Waudio &= W_0 + \tfrac{\alpha}{r} B_R A_R + \tfrac{\alpha}{r} B_S A_S,\\
    r &= 16,\quad \alpha = 32.
  \end{aligned}
  \label{eq:weights}
\end{equation}
Here $r$ is the rank and $\alpha$ the scaling factor of LoRA, and $\thetaR$ and $\thetaS$ denote the matrices $A_R,
B_R$ and $A_S, B_S$ of all adapted layers.

The speaking pass does not receive the spoken question. Its input is \lfm{}'s fixed text-to-speech prompt $c$
(``Perform TTS in Arabic using a male voice.''), followed by the finished answer $y = (y_1, \dots, y_T)$ as text, and the talker
adapter is active at every position of this pass, including the answer text that it reads. The talker defines the probability of the audio frames $\afr = (a_1, \dots, a_N)$, $a_n \in \vocab^{12}$,
given the answer:
\begin{equation}
  \begin{aligned}
    p(\afr \mid y) &= \prod_{n=1}^{N} p_{\phiH}\big(a_n \mid h_n\big),\\
    h_n &= f_{\Waudio}\big(c, y, a_{<n}\big),\\
    p_{\phiH}(a_n \mid h_n) &= \prod_{j=1}^{3} \prod_{k \in S_j}
      p_{\phiH}\big(a_{n,k} \mid h_n, a_{n, S_1 \cup \dots \cup S_{j-1}}\big),
  \end{aligned}
  \label{eq:speech}
\end{equation}
where $h_n$ is the backbone's hidden state at the position of frame $n$, computed with $\Waudio$ from the prompt, the
answer and the preceding frames, and $\phiH$ denotes the parameters of the audio head. Within a frame, the 12 codebooks
are split at random into three groups of four, $S_1$, $S_2$ and $S_3$, and each pass of the audio head predicts one
group given the groups already revealed.

\begin{figure*}[!t]
  \centering
  \subfloat[Internals]{\inputfig{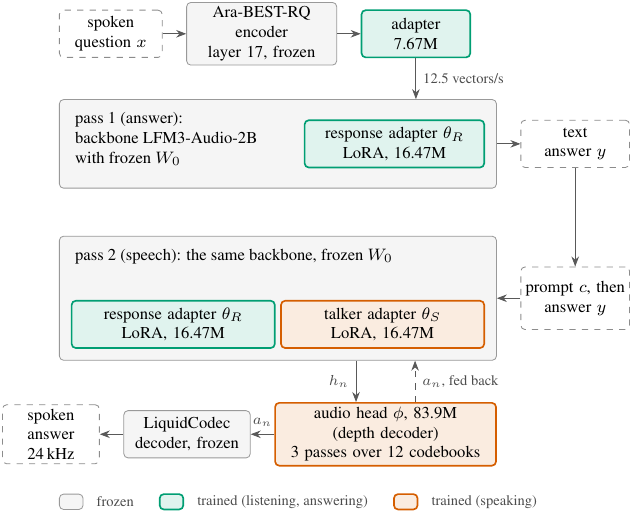}}\hfil
  \subfloat[The two passes of one turn]{\raisebox{14mm}{\inputfig{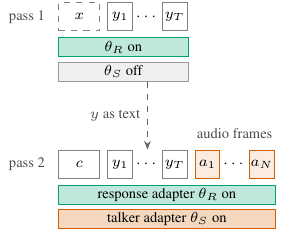}}}
  \caption{Internals of \sysname{}. (a) The listening path feeds the frozen backbone, which writes the answer in a
  first pass with the response adapter and speaks it in a second pass in which the talker adapter is added and the
  audio head turns the hidden states into codec frames; green parts are trained for listening and answering, vermilion
  parts for speaking, and grey parts keep their released weights. (b) The talker adapter is off for the whole first
  pass and on for the whole second pass, which reads the speaking prompt $c$ and the finished answer as text, so the answer is computed with the same weights whether or not speech is produced.}
  \label{fig:internals}
\end{figure*}

The design rests on the separation of the two passes, which \cref{fig:internals}~(b) draws. The answer is written in the
first pass with $\Wtext$, which contains the response adapter and not the talker adapter, and the talker adapter is
switched on only for the speaking pass. The text answer is therefore computed by the same weights whether or not
speech is produced, and under the same decoding it is identical in both cases, so the answering results of \cref{sec:results-answer,sec:results-e2e} hold for the text that the spoken system says. The same separation allows the talker to be
trained while the response adapter is loaded and frozen, so that training for speech cannot alter recognition or
answering.

\subsection{Inference}\label{sec:system-inference}
At inference the spoken question passes once through the listening path, and in the first pass the backbone with the
response adapter generates the text answer, which is decoded greedily. Speech generation starts once the complete
answer is available. The second pass reads the prompt and the answer, from which the punctuation is removed, the audio head predicts the 12 codebook indices of each frame, and the codec decoder converts the frames into a waveform that is streamed to the user. Audio frames are
sampled with the default settings of \lfm{}, a temperature of 1.0, top-k sampling with $k = 128$ and a repetition
penalty of 1.1. The assistant works turn by turn.

\begin{table*}[!t]
  \centering
  \caption{Components of \sysname{} in the Order in Which a Request Passes Through Them}
  \label{tab:components}
  \small
  \begin{tabularx}{\textwidth}{@{}>{\raggedright}p{3.9cm} >{\raggedright}p{3.9cm} r >{\raggedright}p{3.0cm} >{\raggedright\arraybackslash}X@{}}
    \toprule
    Component & Role & Trainable & Trained in & State in the final system \tabularnewline
    \midrule
    \abrq{} encoder (layer 17)            & Arabic speech features                         & 0        & not trained (external)                 & frozen \\
    Adapter                               & maps encoder features into the backbone        & \nAdapter{}    & listening                         & frozen from the answering stage on \\
    Response adapter (LoRA, $r=16$, $\alpha=32$, 153 layers)
                                          & recognition, then brief Najdi answers          & \nRespLora{}   & listening, then answering         & active in both passes; frozen during talker training \\
    Backbone (\lfm{})                     & shared language model                          & 0        & not trained                            & frozen \\
    Talker adapter (LoRA, $r=16$, $\alpha=32$, 153 layers)
                                          & speech generation                              & \nTalkerLora{} & talker training                   & active for the whole speaking pass, off while the answer is written \\
    Audio head (depth decoder)            & predicts the 12 codebook indices of each frame & \nAudioHead{}  & talker training                   & trained copy replaces the original \\
    \codec{} decoder                      & codec frames to 24\,kHz waveform               & 0        & not trained                            & frozen \\
    \bottomrule
  \end{tabularx}
  \tablenote{Only the adapter, the two LoRA adapters and the audio head are trained, 124.5M parameters in total across the three stages, while the encoder, the backbone and the codec decoder keep their released weights.}
\end{table*}

\section{Data}\label{sec:data}

The system uses three kinds of data, namely real speech for listening,
synthetic conversations for answering, and synthetic speech in a single voice for speaking. Every listening result in \cref{sec:results-listen} is
measured on real recordings, and the conversational and talker data are split by conversation, so that no test item
shares a conversation with a training item. \Cref{tab:datasets} gives the size, role and terms of use of each dataset.

\subsection{Real Speech}\label{sec:data-real}
SADA~\cite{alharbi2024sada}, released by SDAIA with the Saudi Broadcasting Authority under CC BY-NC-SA 4.0, contains
668\,h of transcribed Saudi television speech from 57 shows. Its transcripts vary in quality, and its clips include
overlapping speech, music and mislabelled segments, so we select training clips from its official training split in
two tiers by automatic checks. A gold clip has a human transcript that agrees with Whisper large-v3~\cite{radford2023whisper} at a CER of at most 30\%, raises none of the flags of our cleaning pipeline (overlapping
speech, a speaker outlier, a failed or mismatched alignment, a recognition hallucination, a gender mismatch, odd
characters or a forced cut), has an audio bandwidth of at least 5\,kHz, and has a predicted quality (UTMOS~\cite{saeki2022utmos}) of at least the 25th percentile of the dataset. A silver clip may disagree with Whisper up to a
CER of 45\% and may be a speaker outlier, but it must still be free of overlapping speech, failed alignments and
hallucinations, and it has no quality limit. The limits leave room for the errors of Whisper itself on Najdi. As an independent check, Jais-ASR~\cite{ifm2026jaisasr} transcribed a random sample of 6,000 accepted clips, of which 98.4\% also pass the same limit,
with a median CER of 3.9\% on gold clips. All training clips last 1 to 20\,s, and since both tiers exclude overlapping
speech, none of them holds more than one speaker. Only Najdi speech is used for training, 27.4\,h of gold clips
(20,560 clips) and 17.0\,h of silver clips (17,110 clips).

SADA's speaker labels hold only within an episode, so we derive speaker identities from the voices. Each clip is
embedded with the speaker-verification model ECAPA-TDNN~\cite{desplanques2020ecapa}, the embeddings are averaged per
episode and speaker label, and these centroids are clustered over the whole dataset by average linkage on cosine
distance, merging clusters at a distance of at most 0.35, so that one voice keeps one identity across episodes. A clip
whose similarity to its speaker's centroid is below 0.45 is flagged as a speaker outlier. Each voice cluster
contributes at most 3\,h to each tier, which keeps a few frequent presenters from dominating the data, and the gold
clips come from 812 clusters and the silver clips from 1,415. We split SADA by voice cluster, with 15\% of the hours of
each dialect for testing and 5\% for development, so that no test or development voice is heard in training. The split
is speaker-disjoint but not episode-disjoint. From it we take a Najdi test set of 500 of the 4,601 Najdi test clips
(0.66\,h, 80 voice clusters) and all 333 MSA test clips (0.46\,h, 36 clusters), and a fixed set of 200 of the 1,467
development clips is used to choose the best training pass. These test clips pass the same checks as the gold training
clips. We call this split our split, and the meaning probe of \cref{sec:eval-metrics} uses 200 clips of its Najdi
test set.

Published recognisers are reported on the official SADA test split, which keeps the difficult clips that our checks
remove, and we evaluate on it as well. It has 6,189 clips (10.75\,h) from all dialect groups, of which 1,703 clips
(2.07\,h) are labelled Najdi and 1,320 hold more than one speaker. It comes from 116 episodes and our training data
from 3,055, with no episode shared, and only 7 of its 6,189 sentences of 25 letters or more also appear in our
training text.

Two single-speaker sets add clean recordings. Speaker A (65.0\,h) speaks
Gulf Arabic close to Najdi, and Speaker B (55.5\,h) speaks Najdi. We collected speech recordings from two speakers, referred to as Speaker A and Speaker B. Both sets were cleaned with DeepFilterNet~\cite{schroter2022deepfilternet}
to suppress background music, clips damaged by the cleaning were rejected by automatic checks, and the audio is kept
at 24\,kHz. With the 44.4\,h of SADA, the listening model is trained on 164.9\,h in total.

Two public test sets measure listening beyond these sources. The first is 200 clips (0.63\,h) of the Arabic test set
of FLEURS~\cite{conneau2023fleurs}, read MSA released under CC BY 4.0, and the second is the Emirati test set of
Casablanca~\cite{talafha2024casablanca}, 813 clips (0.93\,h) of another Gulf dialect released under CC
BY-NC-ND 4.0. Neither set was used for training or model selection.

\subsection{Synthetic Conversations for Answering}\label{sec:data-conv}
To our knowledge, no public corpus of spoken Najdi conversations with an assistant exists, so the answering model is
trained on an internal collection of synthetic Najdi conversations. Their texts were generated by two language models,
Gemini 4 Carbon and DeepSeek V4.1 Flash, rather than taken from public collections, and their audio was generated with
a third-party text-to-speech model under non-commercial terms. The
answering model is trained on 21,581 turns, in which the spoken question is the input and the Najdi
reply of the assistant is the reference answer, and 300 turns from held-out conversations form the answering test set.
A variant that appears only in the meaning results also learns from the released \lfm{}'s own answers to the same
questions, 19,253 of which were retained after checking. Part of the synthetic conversations was
reviewed by Claude. About 20,000 of the conversations supply the answer texts
that the talker learns to speak.

\subsection{Synthetic Speech for the Talker}\label{sec:data-speech}
The talker learns from answer texts in the style of the answering model, spoken by one male synthetic voice generated
with the same speech model. The voice is not a clone of any speaker in our data. We generated 17,663 clips, about 47\,h, and removed clips
shorter than 1\,s or longer than 20\,s. We hold out 8\% of the conversations for testing.

A first synthetic voice, also generated with a third-party text-to-speech model, serves the study of preference optimisation in
\cref{sec:analysis-po}. For this voice we generated 6,000 clips, 15.7\,h, of answer texts in the same style, again with
8\% held out, and the final system does not use it.

Talker results are reported on two test lists. The first holds 60 held-out texts with reference clips generated in the
synthetic voice. The second holds 40 answers that the answering model generated for held-out questions, which have no
reference clips.

\begin{table*}[!t]
  \centering
  \caption{Datasets Used in This Work, Grouped by Kind}
  \label{tab:datasets}
  \footnotesize
  \begin{tabularx}{\textwidth}{@{}>{\raggedright}p{3.0cm} >{\raggedright}p{3.0cm} >{\raggedright}X >{\raggedright}p{3.1cm} >{\raggedright\arraybackslash}p{1.9cm}@{}}
    \toprule
    Dataset & Kind & Size used and split & Role in this work & Licence or terms \tabularnewline
    \midrule
    \multicolumn{5}{@{}l}{\emph{Real speech}} \\
    SADA 2022 & Saudi television speech, 57 shows & Najdi training 27.4\,h gold (20,560 clips) and 17.0\,h silver
      (17,110 clips); split by voice cluster; development 200 clips; our Najdi test 500 clips (0.66\,h); our MSA test 333 clips (0.46\,h); official test 6,189 clips (10.75\,h), Najdi 1,703 clips
      (2.07\,h) & listening training; listening tests; meaning probe (200 clips of our Najdi test split) & CC BY-NC-SA 4.0 \\
    Speaker A & Gulf Arabic close to Najdi, one speaker & training 65.0\,h & listening training &
      Privately collected data \\
    Speaker B & Najdi speech, one speaker & training 55.5\,h & listening training &
      Privately collected data \\
    FLEURS, Arabic & read MSA sentences & test 200 clips (0.63\,h) & out-of-domain listening test & CC BY 4.0 \\
    Casablanca, Emirati & Emirati dialect speech & test 813 clips (0.93\,h) & listening test on another Gulf dialect &
      CC BY-NC-ND 4.0 \\
    \midrule
    \multicolumn{5}{@{}l}{\emph{Synthetic data}} \\
    Najdi conversations & texts generated by language models, with audio & 21,581 training turns; 300 test turns;
      about 20,000 conversations as answer texts for the talker & answering training; answer texts of the talker &
      internal \\
    First synthetic voice & one voice, third-party TTS & 6,000 clips generated (15.7\,h); 8\% held out & study of preference optimisation
      (\cref{sec:analysis-po}) & research use only \\
    Final synthetic voice & one male voice, third-party TTS & 17,663 clips generated (about
      47\,h); 8\% of conversations held out &
      talker training and test & research use only \\
    \midrule
    \multicolumn{5}{@{}l}{\emph{Text questions}} \\
    Saudi Najdi Dialect Conversations~\cite{haroon2026najdi} & dialogue text generated with GPT-4o & 253 questions &
      end-to-end questions & Apache 2.0 \\
    Voho Saudi Dialogues~\cite{voho2026dialogues} & generated dialogue text & 141 questions & end-to-end questions &
      Apache 2.0 \\
    Absher~\cite{almonef2026absher} & questions on Saudi dialects and culture & 106 questions & end-to-end questions &
      CC BY 4.0 \\
    MMLU; ArabicMMLU & multiple-choice knowledge tests & 500 questions of each & knowledge retention after listening
      training & MIT; CC BY-NC 4.0 \\
    \bottomrule
  \end{tabularx}
  \tablenote{Real speech is used for listening training and for every listening test of \cref{sec:results-listen}, whereas the answers and the speech that the system learns to produce come only from synthetic data, split by conversation.}
\end{table*}

\section{Training}\label{sec:training}

Training proceeds in three stages that follow the path of a request. The listening and answering stages train the
adapter and the response adapter, and the speaking stage trains only the talker adapter and the audio head, while
everything learned before stays frozen. Preference optimisation is studied on top of the talker (\cref{sec:training-po,sec:analysis-po}). Every stage of the final system was trained on a single NVIDIA A100 GPU with
80\,GB of memory, and \cref{tab:settings} lists every setting needed to reproduce the final system.

\subsection{Listening}\label{sec:training-listen}
With the encoder frozen, the adapter and the response adapter are trained together from newly initialised weights to
transcribe speech. Each example is a short conversation in \lfm{}'s chat template, made of the system instruction
``Perform ASR in Arabic.'', a user turn that holds only the audio vectors, and the transcript as the reply, with 15
prompt tokens before the audio and 5 after it. The loss is the next-token cross-entropy on the transcript tokens only.
The adapter is trained with a learning rate of $10^{-3}$ and the response adapter with $10^{-4}$, both with AdamW, a
weight decay of 0.01, a warm-up over the first 5\% of the steps followed by cosine decay, gradient clipping at 1.0 and a
batch size of 8, in bf16. SpecAugment~\cite{park2019specaugment} masks two spans of up to 20 frames in time and two
bands of up to 64 channels in the stored encoder features. A run makes three passes over the data, and the pass with
the lowest loss on the 200 development clips is kept. At test time transcripts are decoded greedily, with at most eight
tokens per second of audio plus 16.

The design choices of the listening path and of this recipe were made on SADA data only, with 10 to 44.4\,h of
training speech. The final listening model keeps this recipe, including the start from newly
initialised weights, the three passes and the choice of the best pass, and adds the two single-speaker sets, Speaker A
and Speaker B, to the 44.4\,h of SADA gold and silver data, 164.9\,h of Najdi and closely related Gulf speech in total
(\cref{sec:data-real}). We train three seeds and report their mean and range, and we keep the best setup trained on SADA alone, which we call the SADA-only listening model, for the official SADA test, for
Casablanca and for the knowledge retention test of \cref{sec:results-listen,sec:results-answer}.

\subsection{Answering}\label{sec:training-answer}
The answering model continues training the response adapter of one of the listening seeds, while the adapter stays
frozen. Each training example is a turn of the synthetic conversations, in which the spoken question passes through the
listening path, the earlier turns of the conversation serve as context, a system instruction asks for a reply in
Najdi, and the Najdi reply of the assistant is the target of a next-token cross-entropy loss. To preserve
transcription, every pass over the conversations also replays 6,000 real gold Najdi clips of SADA with the instruction
to transcribe. We train for two epochs with a batch size of 8, using AdamW with a weight decay of 0.01 and a learning rate of
$10^{-4}$, warmed up over the first 5\% of the steps and then decayed along a cosine schedule. We train three seeds,
and the talker is trained on top of one of them.

\subsection{Speaking: the Base Recipe}\label{sec:training-talker}
The talker trains the talker adapter and the audio head, while the encoder, the adapter, the backbone and the response
adapter stay frozen. The response adapter is loaded during training, so that the speaking pass sees the same weights
$\Waudio$ as at inference, given in \cref{eq:weights}. The talker adapter is initialised as a new LoRA and the audio head from the
released head of \lfm{}. Each training example is a clip of the synthetic voice together with its answer text, preceded by the prompt $c$.
The training text keeps its punctuation. The objective is the masked prediction objective of \lfm{} itself, in which a
random subset $M_n$ of the codebooks of every frame is masked and only the masked indices are predicted, from the
visible ones:
\begin{equation}
  \begin{split}
  \mathcal{L}_{\text{SFT}}(\thetaS, \phiH) = {}& - \mathbb{E}_{M} \sum_{n} \sum_{k \in M_n}\\
  & \log p_{\phiH}\big(a_{n,k} \mid h_n, a_{n, \overline{M}_n}\big),
  \end{split}
  \label{eq:sft}
\end{equation}
where $\overline{M}_n$ is the set of visible codebooks of frame $n$ and the expectation is over the random masks. The
end-of-speech frame is always predicted, so that the talker learns when to stop.

We train for two epochs with a batch size of 8, a learning rate of $5 \times 10^{-5}$ for the audio head and of
$10^{-4}$ for the talker adapter, and a warm-up over the first 3\% of the steps (\cref{tab:talker-settings}). During training,
speech checks transcribe the talker's output for held-out texts with Whisper large-v3~\cite{radford2023whisper}, and
we keep the checkpoint with the lowest CER among those whose speaker similarity to the voice is at least 0.90.

\subsection{Speaking: Preference Optimisation}\label{sec:training-po}
\begin{figure*}[!t]
  \centering
  \inputfig{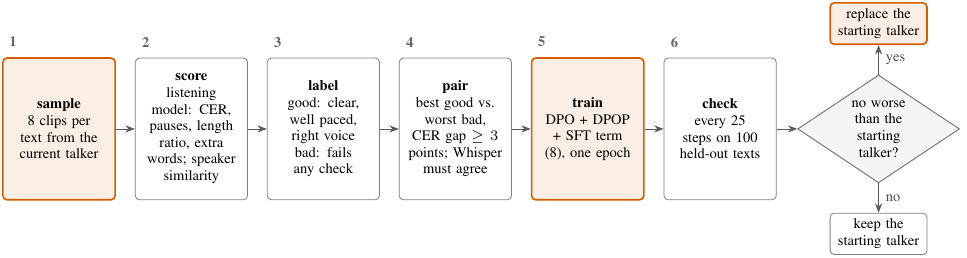}
  \caption{One guarded round of preference optimisation, with the settings of the round on the final talker. Clips that the
  talker samples for the same text are scored by the listening model, labelled and paired, and a pair is kept only if
  Whisper large-v3 ranks it the same way; after training, the new talker replaces the starting one only if the speech
  checks show it is no worse.}
  \label{fig:po-round}
\end{figure*}

Preference optimisation with automatic speech recognisers as judges aims to make a talker clearer, and
\cref{sec:analysis-po} studies how to apply it safely to a small talker. The method adapts direct preference optimisation
(DPO)~\cite{rafailov2023dpo} to speech, in that clips which the talker itself produces for the same text are ranked
by a recogniser and the talker is trained to prefer the clearer clip of each pair. \Cref{fig:po-round} draws one guarded round as it was run on the final talker. The talker sampled eight clips for each of 950 prompt texts, the listening model
transcribed them, and each clip was labelled good or bad from its CER, its pauses, its length, repeated or extra words
and its speaker similarity, with the thresholds listed in \cref{tab:settings}. The clearest good clips of a text were then
paired with its worst bad clips, with at most two pairs per text. In this round only, a pair was also kept only if Whisper large-v3 ranked the two clips in
the same order, which left 599 pairs.

For a pair with the chosen clip $\afr^{c}$ and the rejected clip $\afr^{r}$, the log-ratios of the policy $\pitheta$
being trained to the frozen reference policy $\piref$, a copy of the talker at the start of the round, are
\begin{equation}
  \Delta_c = \log \frac{\pitheta(\afr^{c} \mid y)}{\piref(\afr^{c} \mid y)}, \qquad
  \Delta_r = \log \frac{\pitheta(\afr^{r} \mid y)}{\piref(\afr^{r} \mid y)},
  \label{eq:ratios}
\end{equation}
where $\pi(\afr \mid y)$ is the probability that a talker assigns to a clip, as defined in \cref{eq:speech}. The loss combines DPO,
the DPOP penalty of Pal et al.~\cite{pal2024smaug} and a supervised term on the chosen clip:
\begin{equation}
  \begin{aligned}
    \mathcal{L} = {}& - \log \sigma\Big(\beta \big[\Delta_c - \Delta_r - \lambda \max(0, -\Delta_c)\big]\Big)\\
                    & - \frac{w_{\text{SFT}}}{12 N_c} \log \pitheta(\afr^{c} \mid y),
  \end{aligned}
  \label{eq:po-loss}
\end{equation}
where $\sigma$ is the logistic function, $\beta$ the preference temperature, $\lambda$ the weight of the DPOP penalty
and $w_{\text{SFT}}$ the weight of the supervised term, which is averaged over the 12 codebook indices of each of the
$N_c$ frames of the chosen clip.

Two versions of the method are compared on the first synthetic voice, both on the same samples, four clips for each
of 800 texts. The standard round trains for two epochs on 123 pairs with
$w_{\text{SFT}} = 0.1$ and without the DPOP penalty. The guarded round adds four guards. A single epoch limits memorisation
of the pairs, the DPOP penalty ($\lambda = 5$) and a stronger supervised term
($w_{\text{SFT}} = 0.3$) keep the likelihood of the chosen clips from falling together
with that of the rejected ones, which DPO alone permits~\cite{pal2024smaug}, and counting repeated words as bad in labelling excludes degenerate output from the chosen clips. Finally, the new talker replaces the starting
one only if speech checks show that it is no worse, whereas the standard round let the Whisper CER rise by about 2
points. The guarded round also uses lower learning rates and new label limits, and all of these changes were applied
together. The checks used 30 texts in the standard round, 60 in the guarded round on the first synthetic voice and 100 in
the round on the final voice. \Cref{tab:settings} gives the settings of all rounds.

\begin{table}[!t]
  \centering
  \caption{Main Settings of the Talker's Base Recipe and of the Preference Round on It}
  \label{tab:talker-settings}
  \small
  \begin{tabularx}{\columnwidth}{@{}>{\raggedright}p{2.0cm} >{\raggedright}X >{\raggedright\arraybackslash}X@{}}
    \toprule
    Setting & Base recipe & Preference round \tabularnewline
    \midrule
    Trained & talker adapter (new), audio head (from \lfm{}) & both, from the base talker \\
    Data & synthetic voice, about 47\,h generated, 8\% held out & 599 pairs from 950 texts, 8 clips per text \\
    Epochs & 2 & 1 \\
    Batch size & 8 clips & 4 pairs (8 clips) \\
    Learning rate (head, adapter) & $5 \times 10^{-5}$, $10^{-4}$; warm-up 3\% & $5 \times 10^{-6}$, $2 \times 10^{-5}$ \\
    $\beta$, $\lambda$, $w_{\text{SFT}}$ & none & 0.1, 5, 0.3 \\
    Selection & lowest Whisper CER with speaker similarity $\geq 0.90$ & replace only if CER no worse, extra words
      up by at most 2 points, similarity $\geq 0.95$ \\
    \bottomrule
  \end{tabularx}
  \tablenote{The complete settings are in \cref{tab:settings}.}
\end{table}

\section{Evaluation Protocol}\label{sec:eval}
The evaluation follows the path of a request, with listening, answering and understanding, speaking, and the complete
spoken exchange each measured on fixed test sets (\cref{tab:evaluation}).

\begin{table*}[!t]
  \centering
  \caption{Overview of the Evaluation}
  \label{tab:evaluation}
  \small
  \begin{tabularx}{\textwidth}{@{}>{\raggedright}p{2.1cm} >{\raggedright}X >{\raggedright}p{4.6cm} >{\raggedright\arraybackslash}p{4.1cm}@{}}
    \toprule
    Part & Test material & Metrics & Scored by \tabularnewline
    \midrule
    Listening & our split, Najdi (500 clips) and MSA (333 clips); FLEURS (200 clips); official SADA test (6,189 clips);
      Casablanca, Emirati (813 clips) & CER; WER on the official SADA test and Casablanca & human transcripts \\
    Knowledge & 500 questions of MMLU and 500 of ArabicMMLU, as text & accuracy & answer keys \\
    Answering & 300 held-out conversation turns; understanding probe on 200 clips & echo rate, chrF; chrF and
      meaning score of translations & reference replies; Claude for the meaning score \\
    Speaking & 100 texts: 60 held-out texts with reference clips and 40 answers written by the system & CER, WER, $R$,
      speaker similarity, duration ratio & listening model and Whisper large-v3 \\
    End to end & 500 Najdi questions, spoken and typed; human review of 30 spoken answers & Meaning (0/1) and Najdi (0--2); ratings
      of the spoken answers & DeepSeek-V4-Pro-0813; two native speakers of Najdi \\
    \bottomrule
  \end{tabularx}
  \tablenote{Each part of the system has its own test sets, metrics and judges.}
\end{table*}

\subsection{Metrics}\label{sec:eval-metrics}
Recognition and the intelligibility of speech are both measured by the character error rate. For a reference of $N$
characters and a hypothesis aligned to it with $S$ substitutions, $D$ deletions and $I$ insertions,
\begin{equation}
  \mathrm{CER} = \frac{S + D + I}{N} \times 100\%.
  \label{eq:cer}
\end{equation}
Published Arabic recognition numbers are hard to compare because each paper normalises text differently, so both texts
are normalised before scoring under one of two protocols, and every results table names its protocol. Protocol P1, our own,
removes diacritics, maps the alef forms \ar{إ أ آ ٱ} to \ar{ا}, alef maqsura \ar{ى} to \ar{ي}, taa marbuta \ar{ة} to
\ar{ه} and the hamza carriers \ar{ؤ} and \ar{ئ} to \ar{و} and \ar{ي}, maps Eastern Arabic digits to Western digits,
replaces punctuation by spaces and lower-cases Latin letters. CER, with spaces counted, and WER are then computed over
the whole test set. Protocol P2 follows Abdelkhalik~\cite{abdelkhalik2026gemma}, so that our listening numbers can be read against
that work. It applies Unicode NFKC normalisation, removes diacritics, tatweel, punctuation and non-Arabic characters,
unifies the same letter forms as P1, collapses letters repeated three or more times and keeps digits as written; CER,
with spaces removed, and WER are computed per utterance and averaged, so that every utterance counts equally whatever
its length. CER is
the primary measure because orthographic variation in dialectal Arabic inflates the word error rate (WER), which is given
beside it for the official SADA test, for Casablanca and for speaking.

The listening model was trained on clips of at most 20\,s, and it tends to stop early or repeat itself on longer
input. In chunked decoding, clips longer than 20\,s are therefore cut at quiet points into pieces of at most 20\,s,
which are decoded one by one and joined. Chunked decoding is used for the comparison with published recognisers on the
official SADA test and on Casablanca, which contain longer clips. The development runs of the listening path are
decoded on whole clips, which makes no difference on our split, since it has no clip longer than 20\,s, and each table
states which decoding it uses.

The CER of a talker depends on the texts it reads and on the recogniser that transcribes it, which we call the judge.
To compare talkers tested on different texts, we divide the CER of the system output by the CER of reference
recordings of the same texts, scored by the same judge:
\begin{equation}
  R = \frac{\mathrm{CER}_{\text{judge}}(\text{system output})}
           {\mathrm{CER}_{\text{judge}}(\text{reference recordings})}.
  \label{eq:ratio}
\end{equation}
A value of $R = 1$ means that the output is as intelligible to the judge as its reference. For our talkers the reference
recordings are clips in the synthetic training voice.

When the system speaks its own answer no recording exists, so the spoken answer is transcribed and compared with the
text that the answering model produced, following Fang et al.~\cite{fang2025llamaomni2}. This speech-versus-own-text CER
measures whether the voice says what the model wrote. Speaker similarity is the cosine similarity between speaker
embeddings $\mathbf{e}$ of a synthetic clip and of a reference clip of the target voice,
\begin{equation}
  \mathrm{SIM} = \frac{\mathbf{e}_{\text{syn}} \cdot \mathbf{e}_{\text{ref}}}
                      {\lVert \mathbf{e}_{\text{syn}} \rVert \, \lVert \mathbf{e}_{\text{ref}} \rVert}.
  \label{eq:sim}
\end{equation}
The embeddings come from the speaker-verification model WavLM-base-plus-sv~\cite{chen2022wavlm}. The duration ratio
divides the length of a synthetic clip by the length of its reference clip.

Answers are scored against the reference replies of the answering test set with chrF~\cite{popovic2015chrf}, and the
echo rate is the share of replies that repeat the question instead of answering it. Understanding is probed on 200 clips
of our held-out Najdi test split of SADA. The model translates each clip into English from three inputs, the speech
itself, its own transcript and the gold transcript. Each translation is compared by chrF with the translation that the
released \lfm{} produces from the gold transcript, and it is rated by Claude for preserved meaning on a scale of 0 to 100.
The gap between the scores from speech and from the transcripts shows whether meaning reaches the backbone through the
listening path.

Knowledge retention after listening training is measured without audio as zero-shot accuracy on 500 questions of MMLU~\cite{hendrycks2021mmlu} and 500 of ArabicMMLU~\cite{koto2024arabicmmlu}, taking as the answer the option letter with
the highest score at the first answer position. Each model is tested with the normal prompt and with an empty reasoning
block after the prompt, which makes every model answer at once, and differences from the released \lfm{} on the same
questions carry a paired bootstrap interval.

\subsection{Judges and Human Review}\label{sec:eval-judges}
Two recognisers judge the speech of the talkers, our listening model and Whisper large-v3~\cite{radford2023whisper}, the
most common judge in the literature. Neither was trained on the synthetic voices, and every CER of the talkers is reported by both.

Each of the 500 end-to-end questions is asked twice, once spoken and once typed. The answering model and the released
\lfm{} both answer them, with the same system instruction, prompt format, empty reasoning block, greedy decoding and limit
of 256 tokens. The instruction asks for a short answer in Najdi and is the one used to train the answering model. The
answers are scored as text by an LLM judge~\cite{zheng2023judging},
DeepSeek-V4-Pro-0813~\cite{deepseek2026v4}. The Meaning score of an answer is 1 if it
satisfies the grading key of the question and says nothing false, unsafe or contradicting the question, and 0 otherwise,
and the share of answers with a score of 1 is reported as the share of correct answers. The Najdi score is 2 for natural Najdi, 1 for general Saudi or a mixture with formal Arabic, and 0 for formal Arabic only,
another dialect or a reply that is not in Arabic. The judge also marks replies that only repeat the question, and the Najdi average leaves these replies
out. Differences between two systems carry a paired bootstrap interval over the 500 questions. The LLM judge used the rubric in \cref{app:rubric} and did not see the name of the system that wrote the
reply. DeepSeek models also wrote part of the training conversations, and the human review provides an independent check.

In the human review, two native speakers of Najdi independently judged the spoken answers of the system to 30 of the 500
questions,
drawn at random within each category in proportion to the full set. One unclear question was replaced before any answer
was seen. The raters judged Meaning (0 or 1) and Najdi (0 to 2) as defined above, whether the question sounds Najdi, and
the clarity and the accent of the spoken answer on scales from 1 to 5.

\subsection{End-to-End Questions}\label{sec:eval-set}
The end-to-end test holds 500 single-turn questions in Najdi. They were spoken with the same text-to-speech model as the training conversations, in one male and one
female synthetic voice, both of which also occur in the training conversations of the answering model. The questions come
from three public sources. Of the 500, 253 are taken from Saudi Najdi Dialect
Conversations~\cite{haroon2026najdi}, whose dialogues were generated with GPT-4o, 141 from Voho Saudi Dialogues~\cite{voho2026dialogues}, and 106 from Absher~\cite{almonef2026absher}, a set of questions on Saudi dialects and
culture. The first two sources consist of generated dialogues, so 394 of the 500 questions are based on generated text.
The Absher questions are based on items that it labels Central (98) or General (8), the latter for expressions used
across regions, and none is based on an item from the other regions only. The questions, reference answers and grading
keys were revised with Claude Opus 5.5 and reviewed by two reviewers. The questions fall into 11 categories, the largest of which are everyday reasoning (130
questions), contextual inference (93) and dialect vocabulary (61); \cref{tab:questions} lists all of them. Each question has a
grading key that states what a correct answer must contain. For 362 questions the key requires one specific point, and
for the other 138, such as requests for a plan or a social reply, it accepts several good answers.

\subsection{Statistics}\label{sec:eval-stats}\label{sec:eval-noise}
The listening and answering models were each trained with three seeds, and their results are the mean with the range
over seeds, whereas each talker was trained once. Training is not fully deterministic even with a fixed seed, and four
runs of one listening setup with 10\,h of data gave a Najdi CER between 11.4\% and 12.7\% on our split, a spread of 1.3
points. A difference between two setups therefore counts under a two-part rule. Two setups with three seeds each differ
when their seed ranges do not overlap, and a setup with a single run, marked as such, differs from its reference only
when the gap exceeds 1.3 points; smaller differences are reported as within the noise. The uncertainty due to the test
set is a 95\% interval from a bootstrap over utterances with 2,000 resamples, and two systems are compared by a paired
bootstrap on the same utterances, with the three seeds of a model averaged utterance by utterance. A difference is
significant when its 95\% interval excludes zero. Differences are computed before rounding, so they can differ in the last
digit from the difference of the rounded values. The talker test lists hold 60 and 40 texts, so differences smaller
than about one point fall inside their 95\% intervals.

\section{Results}\label{sec:results}

\subsection{Listening}\label{sec:results-listen}
The final listening model transcribes our Najdi test split with a CER of 7.7\% against 64.0\% for the released \lfm{},
and among the design choices tested on equal data, replacing the audio encoder lowers the CER most (\cref{tab:devpath}). Adapting the released
encoder with LoRA and fine-tuning its projector on 10\,h of Najdi speech brings its CER down to 19.1\%,
and the frozen \abrq{} with the adapter alone reaches 12.2\% on the same data, with fewer trained parameters. Adding the
response adapter at 10\,h and SpecAugment at 27.4\,h each lower the CER by less than the noise, whereas more data lowers
it in every step, from 11.5\% at 10\,h to 9.6\% (mean of four runs) with 27.4\,h of gold clips and 8.5\% with the silver clips added. The silver
clips lower the Najdi CER from 9.2\% to 8.5\% but raise the FLEURS CER from 12.0\% to 13.4\%, and neither pair of seed
ranges overlaps. The
SADA-only listening model that results from these steps keeps a large gap to the released model on clean read MSA as
well, 13.4\% against 33.0\% on FLEURS. The two single-speaker sets then lower the Najdi CER to 7.7\% and the
FLEURS CER to 9.5\%, and every run of the final listening model is better than every run of the SADA-only model on
both sets (\cref{tab:seeds}).

\begin{table*}[!t]
  \centering
  \caption{Development Path of the Listening Model on Our Split}
  \label{tab:devpath}
  \small
  \begin{tabularx}{\textwidth}{@{}>{\raggedright}X r r l r r@{}}
    \toprule
    Step & Training speech (h) & Trained & Najdi & MSA & FLEURS \tabularnewline
    \midrule
    Released \lfm{}                                             & 0 & 0 & 64.0 (1)          & 48.4 & 33.0 \\
    Own encoder adapted with LoRA, projector fine-tuned          & 10    & 9.20M  & 19.1 (1)          & 19.0 & 29.8 \\
    Frozen \abrq{} (layer 17) and adapter                        & 10    & 7.67M  & 12.2 (11.4--12.7) & 8.2  & 11.4 \\
    + response adapter                                           & 10    & 24.14M & 11.5 (11.3--11.8)$^{\ast}$ & 8.1 & 11.9 \\
    + gold clips up to 27.4\,h                                   & 27.4  & 24.14M & 9.6 (9.2--10.1)   & 6.3  & 12.0 \\
    + SpecAugment                                                & 27.4  & 24.14M & 9.2 (9.1--9.3)$^{\ast}$ & 6.5 & 12.0 \\
    + silver clips (SADA-only listening model)                   & 44.4  & 24.14M & 8.5 (8.4--8.8)    & 5.8  & 13.4 \\
    + two single-speaker sets, Speakers A and B (final listening model)     & 164.9 & 24.14M & 7.7 (7.6--7.8)    & 4.7  & 9.5 \\
    \bottomrule
  \end{tabularx}
  \tablenote{CER in \%, P1, whole-clip decoding. Each row adds one change to the row above, except that the second row adapts the released encoder; three seeds with their range unless marked (1) for a single run, and the 10\,h row with \abrq{} and the adapter and the first 27.4\,h row are each the mean of four runs, with seed 0 trained twice. $^{\ast}$Change within the noise of \cref{sec:eval-noise}.}
\end{table*}

The response adapter makes the model more robust on the difficult clips that our checks remove (\cref{tab:response-adapter}). Both
setups were trained on the same 27.4\,h of gold clips with three seeds each. On the clips of the official SADA test that hold more than one speaker, the response adapter lowers the CER from 42.8\% to
35.1\%, and on clips with an unknown dialect label from 47.4\% to 40.3\%, while on the Emirati speech of Casablanca the two
setups are level. On our filtered Najdi split the difference is 0.7 points, with overlapping ranges. On FLEURS it costs 2.2 points, with no overlap between the seed ranges, so the low-rank adapter on the frozen
backbone trades some accuracy on clean read MSA from another source for robustness on spontaneous broadcast speech.

\begin{table}[!t]
  \centering
  \caption{What the Response Adapter Adds to the Adapter}
  \label{tab:response-adapter}
  \footnotesize
  \setlength{\tabcolsep}{3pt}
  \begin{tabularx}{\columnwidth}{@{}>{\raggedright}X l l@{}}
    \toprule
    Test set & Adapter only & Both adapters \tabularnewline
    \midrule
    Trained parameters                & 7.67M             & 24.14M \\
    Our split, Najdi                  & 10.3 (9.9--10.6)  & 9.6 (9.2--10.1) \\
    Official SADA, Najdi              & 18.2 (17.5--18.5) & 16.7 (15.7--17.5) \\
    Official SADA, several speakers   & 42.8 (41.9--43.5) & 35.1 (33.3--38.4) \\
    Official SADA, unknown label      & 47.4              & 40.3 \\
    Casablanca, Emirati               & 17.4              & 17.6 \\
    FLEURS, Arabic                    & 9.8 (8.6--10.7)   & 12.0 \\
    \bottomrule
  \end{tabularx}
  \tablenote{Both setups were trained on the same 27.4\,h of gold clips without SpecAugment or silver clips. CER in \%, P1, whole-clip decoding; mean of three seeds, ranges in parentheses where given. With both adapters, seed 0 is the second of its two runs in \cref{tab:seeds}, whereas \cref{tab:devpath} averages all four runs.}
\end{table}

On our Najdi split, the final listening model has the second-lowest CER of the six systems tested on the same clips, 7.7\%
(\cref{tab:our-split}). This is lower than the CER of Cohere Transcribe Arabic~\cite{cohere2026transcribe} with 8.7\%, Qwen3-ASR
1.7B~\cite{qwen3asr2026} with 9.8\%, Whisper large-v3 with 11.7\% and the Arabic FastConformer of NVIDIA~\cite{nvidia_fastconformer} with 13.5\%, while Jais-ASR~\cite{ifm2026jaisasr} reaches 6.9\%. On read and formal
speech, the final listening model has the third-lowest CER on the MSA clips of our split, 4.7\%, and it reaches 9.5\% on
FLEURS against 2.4--4.7\% for the recognisers.

\begin{table*}[!t]
  \centering
  \caption{Final Listening Model and Five Published Recognisers on the Same Clips of Our Split and of FLEURS}
  \label{tab:our-split}
  \small
  \setlength{\tabcolsep}{5pt}
  \begin{tabular}{@{}l r l l l l l l@{}}
    \toprule
    Test set & Clips & Final listening & Jais-ASR & Cohere & Qwen3-ASR 1.7B & Whisper large-v3 & FastConformer \\
    \midrule
    Our split, Najdi & 500 & 7.7 & 6.9 & 8.7 & 9.8 & 11.7 & 13.5 \\
     & & \scriptsize 7.6--7.8 & \scriptsize 6.2--7.5 & \scriptsize 7.5--10.0 & \scriptsize 9.1--10.5
       & \scriptsize 10.5--13.1 & \scriptsize 12.5--14.5 \\[1pt]
    Our split, MSA & 333 & 4.7 & 2.7 & 3.3 & 4.8 & 5.4 & 5.3 \\
     & & \scriptsize 4.7--4.9 & \scriptsize 2.3--3.2 & \scriptsize 2.6--4.1 & \scriptsize 4.2--5.4
       & \scriptsize 4.1--7.4 & \scriptsize 4.4--6.2 \\[1pt]
    FLEURS, Arabic & 200 & 9.5 & 4.1 & 2.4 & 4.2 & 3.4 & 4.7 \\
     & & \scriptsize 9.0--9.9 & \scriptsize 2.5--6.2 & \scriptsize 1.2--4.3 & \scriptsize 2.8--6.0
       & \scriptsize 2.2--5.2 & \scriptsize 3.2--6.8 \\
    \bottomrule
  \end{tabular}
  \tablenote{CER in \% (P1, whole-clip decoding for our model). The second line gives the range over three seeds for our model and the 95\% bootstrap interval for the recognisers, which are single runs.}
\end{table*}

The official SADA test and Casablanca are scored with the SADA-only listening model (\cref{tab:official}). On the Najdi
clips of the official test it reaches 15.4\% under P1 (95\% bootstrap interval 14.3--17.7), level with Qwen3-ASR and
Cohere and 4.4 points better than Whisper and FastConformer in the paired bootstrap (\cref{tab:bootstrap-p1}). Under P2 it stays
level with Qwen3-ASR and Cohere on these clips (26.8\% against 27.0\% and 24.7\%), while the CER of Whisper rises to
44.2\% and that of FastConformer to 35.8\% (\cref{tab:bootstrap-p2}). On the 1,150 clips that SADA labels Khaliji, a kind of
Gulf speech that this model was not trained on, it reaches 20.3\% under P1, level with Cohere (20.3\%) and Qwen3-ASR
(19.7\%), and 3.8 and 5.4 points better than Whisper and FastConformer in the paired bootstrap
(\cref{tab:groups-p1,tab:bootstrap-p1}). Under P2 it stays level with Qwen3-ASR, is 3.0 points behind Cohere, and is
14.3 and 7.7 points better than Whisper and FastConformer (\cref{tab:bootstrap-p2}). On Casablanca, a test on another Gulf dialect that was never
seen in training, it reaches 17.8\% under P1, better than FastConformer and Whisper. Jais-ASR has the lowest CER on both test sets,
with a lead of 5.2 points over the SADA-only model on the official Najdi clips. Over all dialect groups the CER of the
SADA-only model is 24.4\%, and its distance to the dedicated recognisers is largest on clips with more than one speaker
and on clips without a dialect label (\cref{tab:groups-p1,tab:groups-p2}).

\begin{table*}[!t]
  \centering
  \caption{SADA-Only Listening Model and Five Published Recognisers on the Official SADA Test and on the Emirati Test Set of Casablanca}
  \label{tab:official}
  \footnotesize
  \setlength{\tabcolsep}{3.5pt}
  \begin{tabular}{@{}l r l l l l l l@{}}
    \toprule
    Test set & Clips & SADA-only listening & Jais-ASR & Cohere & Qwen3-ASR 1.7B & Whisper large-v3 & FastConformer \\
    \midrule
    Official, Najdi & 1,703 & 15.4 (34.3) & 10.3 (25.6) & 17.6 (30.1) & 15.5 (37.5) & 19.8 (38.7) & 19.9 (40.1) \\
     & & \scriptsize 15.2--15.8 & \scriptsize 9.7--11.0 & \scriptsize 15.4--20.1 & \scriptsize 14.7--16.4
       & \scriptsize 18.6--21.2 & \scriptsize 18.8--21.0 \\[1pt]
    \quad same, P2 & 1,703 & 26.8 (49.7) & 17.3 (37.9) & 24.7 (44.8) & 27.0 (54.7) & 44.2 (64.6) & 35.8 (57.9) \\
     & & \scriptsize 25.1--27.9 & \scriptsize 16.3--18.4 & \scriptsize 22.4--27.7 & \scriptsize 25.8--28.2
       & \scriptsize 41.2--47.8 & \scriptsize 34.3--37.4 \\[1pt]
    Official, all & 6,189 & 24.4 (46.8) & 14.6 (31.7) & 21.4 (35.8) & 19.8 (43.5) & 24.8 (44.2) & 23.5 (45.2) \\
     & & \scriptsize 23.0--26.0 & \scriptsize 13.6--15.9 & \scriptsize 20.4--22.6 & \scriptsize 19.3--20.4
       & \scriptsize 23.9--25.6 & \scriptsize 23.0--24.1 \\[1pt]
    \quad same, P2 & 6,189 & 31.0 (54.5) & 20.7 (40.6) & 27.1 (46.3) & 28.1 (54.4) & 44.0 (63.2) & 35.2 (56.7) \\
     & & \scriptsize 29.2--32.5 & \scriptsize 19.3--23.1 & \scriptsize 26.0--28.3 & \scriptsize 27.4--28.8
       & \scriptsize 42.2--45.8 & \scriptsize 34.4--36.0 \\[1pt]
    Casablanca, Emirati & 813 & 17.8 (49.4) & 12.9 (41.7) & 13.3 (40.5) & 16.7 (50.5) & 19.1 (51.1) & 21.0 (54.3) \\
     & & \scriptsize 17.3--18.3 & \scriptsize 12.3--13.7 & \scriptsize 12.4--14.1 & \scriptsize 16.0--17.5
       & \scriptsize 17.8--20.3 & \scriptsize 20.1--22.0 \\[1pt]
    \quad same, P2 & 813 & 18.7 (50.3) & 12.1 (41.7) & 13.4 (41.4) & 17.0 (51.6) & 19.7 (52.9) & 22.0 (55.7) \\
     & & \scriptsize 18.0--20.1 & \scriptsize 11.4--13.0 & \scriptsize 12.3--14.5 & \scriptsize 16.1--17.9
       & \scriptsize 18.4--21.0 & \scriptsize 20.8--23.3 \\[1pt]
    \bottomrule
  \end{tabular}
  \tablenote{CER (WER) in \%, P1 unless marked. The SADA-only model uses chunked decoding. The second line gives the range of the CER over three seeds for our model and the 95\% bootstrap interval for the recognisers, which are single runs.}
\end{table*}

\subsection{Answering and Understanding}\label{sec:results-answer}
Answer training turns the listening model into an assistant that answers in Najdi. The share of replies that repeat the
question falls from 85\% to at most 2\%, and the CER rises by less than one point (\cref{tab:answering}). On the 300 held-out
turns, chrF against the reference replies rises from 12.5 for the listening model to 23.4 (mean of three seeds, range
23.3--23.6). All three answering seeds start from the same listening
seed, whose CER in the answering pipeline is 7.7\%, 4.6\% and 10.0\% on our Najdi split, our MSA split and FLEURS (P1). Averaged over the three
answering seeds these become 7.9\%, 5.0\% and 10.8\%, and the seed used in the final system reaches 7.7\%, 4.8\% and
10.1\%.

General knowledge is preserved after listening training (\cref{tab:knowledge}). Against the
released \lfm{} on the same text questions, the SADA-only listening model is level on English MMLU with the normal
prompt (56.3\% against 56.2\%) and gains 6.1 points with the empty reasoning block. On ArabicMMLU it gains 7.1 points
with the normal prompt, an interval that excludes zero, and 2.5 points with the empty reasoning block, an interval that
includes it. No setting shows a loss, so the low-rank adapter on the frozen backbone
leaves the general knowledge of the model in place and, on Arabic questions, appears to improve it.

\begin{table}[!t]
  \centering
  \caption{Knowledge Retention After Listening Training, for the SADA-Only Listening Model}
  \label{tab:knowledge}
  \footnotesize
  \setlength{\tabcolsep}{3pt}
  \begin{tabular}{@{}l l r r r@{}}
    \toprule
    Questions & Prompt & Released & SADA-only & Difference \\
    \midrule
    MMLU       & normal          & 56.2 & 56.3 & $+0.1$ \\
               &                 &      &      & \scriptsize [$-1.5$, $+1.9$] \\
    MMLU       & empty & 41.4 & 47.5 & $+6.1$ \\
               &                 &      &      & \scriptsize [$+3.3$, $+9.0$] \\
    ArabicMMLU & normal          & 40.2 & 47.3 & $+7.1$ \\
               &                 &      &      & \scriptsize [$+3.4$, $+10.7$] \\
    ArabicMMLU & empty & 43.2 & 45.7 & $+2.5$ \\
               &                 &      &      & \scriptsize [$-1.1$, $+6.1$] \\
    \bottomrule
  \end{tabular}
  \tablenote{Text-only accuracy (\%) on 500 MMLU and 500 ArabicMMLU questions, zero-shot, mean of three seeds, with the difference from the released \lfm{} and its 95\% paired bootstrap interval. With the ``empty'' prompt an empty reasoning block follows the prompt, so the model answers at once.}
\end{table}

\begin{table}[!t]
  \centering
  \caption{Answering: the Listening Seed From Which Answer Training Starts, and the Answering Model}
  \label{tab:answering}
  \small
  \setlength{\tabcolsep}{3pt}
  \begin{tabularx}{\columnwidth}{@{}>{\raggedright}X r r@{}}
    \toprule
    Measure & Listening seed\textsuperscript{a} & Answering model \tabularnewline
    \midrule
    chrF, 300 held-out turns       & 12.5 & 23.4 (23.3--23.6) \\
    Echo rate (\%)                 & 85   & 0--2 \\
    CER, SADA Najdi split (\%, P1) & 7.7 & 7.9 (7.7--8.1) \\
    CER, SADA MSA split (\%, P1)   & 4.6 & 5.0 (4.8--5.2) \\
    CER, FLEURS (\%, P1)           & 10.0 & 10.8 (10.1--11.5) \\
    
    \bottomrule
  \end{tabularx}
  \tablenote{Mean of three seeds with their range for the answering model. Answer training removes echoing and raises chrF, while CER rises by less than one point.}
  \par\smallskip\raggedright\footnotesize \textsuperscript{a}Seed 1 of the final listening model, scored again in the
  answering pipeline; its listening run gives 7.6\%, 4.7\% and 9.9\% (\cref{tab:seeds}).
\end{table}

Learning from the released model's own answers as well offers a trade-off, in which the variant carries more meaning from
speech and transcribes worse, while answer training on Najdi replies alone keeps the understanding of speech where it was
(\cref{tab:understanding}). On the 200 clips
of the meaning probe, chrF of the translation from speech is 35.9 for the listening model and 36.8 for the answering
model, against 39.5 for the variant (three seeds each). In one blind rating session, in which the translations of each
clip were shuffled and the model hidden, the meaning score from speech rose by $+1.5$ points from the listening seed to
the answering model (95\% interval $-2.5$ to $+5.8$) and by $+6.8$ points to the variant ($+1.8$ to $+11.8$). The gap
between the score from the model's own transcript and the score from speech is 14.5 points for the listening seed and
13.0 for the answering model, and 1.7 points for the variant, whose own transcripts carry less meaning because its CER on
these clips is 8.6--9.3\% against 7.5--8.1\% for the answering model.

\begin{table}[!t]
  \centering
  \caption{Understanding: Translation of 200 SADA Najdi Test Clips Into English}
  \label{tab:understanding}
  \footnotesize
  \setlength{\tabcolsep}{2pt}
  \begin{tabular}{@{}l r r r r r@{}}
    \toprule
    & \multicolumn{3}{c}{chrF, three seeds} & \multicolumn{2}{c}{Meaning, one seed} \\
    \cmidrule(lr){2-4}\cmidrule(l){5-6}
    Model & Speech & Own & Gold & Speech & Own \\
    \midrule
    Listening & 35.9 & 44.6 & 50.4 & 39.0 & 53.5 \\
     & \scriptsize 34.2--37.8 & \scriptsize 44.2--45.0 & \scriptsize 49.3--51.6 & & \\
    Answering & 36.8 & 43.8 & 49.8 & 40.5 & 53.5 \\
     & \scriptsize 36.8--36.9 & \scriptsize 43.4--44.0 & \scriptsize 49.6--50.1 & & \\
    Variant\textsuperscript{a} & 39.5 & 45.4 & 52.4 & 45.8 & 47.5 \\
     & \scriptsize 39.2--40.1 & \scriptsize 45.0--45.8 & \scriptsize 52.3--52.5 & & \\
    \bottomrule
  \end{tabular}
  \tablenote{The model translates from speech, from its own transcript (Own) and from the gold transcript (Gold). chrF is the mean of three seeds (range) against the released \lfm{}'s translation of the gold transcript; the meaning score (0--100) comes from one blind rating session with one seed per model. Learning from the released model's own answers raises the scores from speech.}
  \par\smallskip\raggedright\footnotesize \textsuperscript{a}Also trained on the released \lfm{}'s own answers, with the
  adapter trained.
\end{table}

\subsection{Speaking}\label{sec:results-speak}
The final talker speaks held-out answer texts with a CER of 3.5\% (listening-model judge, P1, 95\% interval 2.7--4.3),
against 1.6\% (1.1--2.2) for the reference clips of the same texts in the synthetic voice, and it says its own answers
with a CER of 2.3\% (1.5--3.3) against the text that the answering model wrote (\cref{tab:speaking}). Whisper large-v3 gives
4.1\% and 4.0\% for the same two sets and 1.6\% for the reference clips, so the ratio to the reference recordings is 2.2
with the listening model and 2.5 with Whisper. The word error rates follow the same order, from 6.2--6.6\% for the
reference clips to 12.5--14.4\% for held-out texts spoken by the final talker. Speaker similarity to the voice is 0.986
on the held-out texts (WavLM-base-plus-sv), and the duration of the talker's clips is 0.98 of that of the reference
clips.

\begin{table*}[!t]
  \centering
  \caption{Speaking: CER With Its 95\% Bootstrap Interval and WER, Scored by Two Judges}
  \label{tab:speaking}
  \small
  \begin{tabular}{@{}l l r r r r@{}}
    \toprule
    & & \multicolumn{2}{c}{Listening model} & \multicolumn{2}{c}{Whisper large-v3} \\
    \cmidrule(lr){3-4}\cmidrule(l){5-6}
    Speech & Texts & CER & WER & CER & WER \\
    \midrule
    Final talker                                & 60 held-out    & 3.5 [2.7, 4.3] & 12.5 & 4.1 [3.1, 5.3] & 14.4 \\
    Reference clips, synthetic voice            & 60 held-out    & 1.6 [1.1, 2.2] & 6.6  & 1.6 [1.1, 2.4] & 6.2 \\
    Final talker                                & 40 own answers & 2.3 [1.5, 3.3] & 8.5  & 4.0 [2.8, 5.6] & 12.8 \\

    \midrule
    \multicolumn{6}{@{}l}{Ratio to reference recordings $R$, held-out texts: 2.2 (listening model), 2.5 (Whisper)} \\
    
    \bottomrule
  \end{tabular}
  \tablenote{In \%, P1, on 60 held-out texts and 40 answers written by the system. The final talker reads held-out texts with a CER of 3.5\% by the listening model and 4.1\% by Whisper.}
\end{table*}

\subsection{End to End}\label{sec:results-e2e}
On the 500 spoken questions the system answers 26.6\% correctly, against 1.2\% for the released \lfm{}, a gain of 25.4
points (95\% interval 21.4 to 29.4; \cref{tab:e2e}). With typed questions it reaches 33.4\% against 10.4\%, a gain of 23.0
points (18.6 to 27.6). It also answers in the dialect. Its Najdi score is 1.41 out of 2 for spoken questions, against 0.07
for the released model, and the judge rates 45.6\% of its answers as natural Najdi and only 4.4\% as formal Arabic or
another dialect. It repeats the question in 0.6\% of its replies, and none of them is cut off by the token limit.

\begin{table*}[!t]
  \centering
  \caption{Answers to the 500 Najdi Questions, Scored by the LLM Judge}
  \label{tab:e2e}
  \small
  \begin{tabular}{@{}l l r r r r@{}}
    \toprule
    System & Question & Correct, \% [95\% interval] & Najdi (0--2) & Repeats the question, \% & Cut off, \% \\
    \midrule
    Our system      & spoken & 26.6 [22.8, 30.4] & 1.41 & 0.6  & 0.0 \\
    Released \lfm{} & spoken & 1.2 [0.4, 2.2]   & 0.07 & 8.4  & 6.2 \\
    Our system      & typed  & 33.4 [29.4, 37.6] & 1.43 & 0.2  & 0.0 \\
    Released \lfm{} & typed  & 10.4 [7.8, 13.4]  & 0.34 & 25.6 & 38.2 \\
    \bottomrule
  \end{tabular}
  \tablenote{Both models use the same prompt. The Najdi average leaves out replies that repeat the question and replies of
  three words or fewer.}
\end{table*}

Asking by voice instead of text costs 6.8 points (2.4 to 11.4). The model transcribes the same spoken questions with a CER of 1.2\% (P1), which suggests that most of this gap comes from answering from audio and not from misheard words. By category,
the system does best on social reasoning (40\%), everyday planning (38\%) and everyday reasoning (33\%), and least well on
dialect vocabulary (7\%) and dialect pragmatics (6\%).

In the human review, the two raters give the spoken answers an average of 3.72 out of 5 for clarity and 3.55 for accent
(\cref{tab:human}), and 68\% of the clarity ratings are 4 or 5. Neither rater described any answer as purely formal Arabic
or as another dialect, and 57\% of the ratings are the highest score, natural Najdi. The raters accept 35\% of the answers
as correct. On the same 30 answers the LLM judge accepts 10\%, fewer than either rater (50\% and 20\%), and it agrees with
them on 53\% and 83\% of the answers, which suggests that the automatic scores are on the strict side. The
raters find that half of the questions sound as a Najdi speaker would say them, and they give the same rating for 47\% of
the questions. This fits the origin of the questions, most of which come from generated dialogues (\cref{sec:eval-set}).

\begin{table}[!t]
  \centering
  \caption{Human Review of 30 Spoken Answers by Two Native Speakers of Najdi}
  \label{tab:human}
  \footnotesize
  \setlength{\tabcolsep}{2pt}
  \begin{tabular}{@{}l r r r r@{}}
    \toprule
    Rating & Rater 1 & Rater 2 & Mean [95\% interval] & \shortstack[r]{Same\\rating, \%} \\
    \midrule
    Clarity of the speech (1--5) & 3.90 & 3.53 & 3.72 [3.32, 4.07] & 50 \\
    Najdi accent (1--5)          & 3.73 & 3.37 & 3.55 [3.25, 3.83] & 27 \\
    Najdi wording (0--2)         & 1.70 & 1.43 & 1.57 [1.45, 1.67] & 40 \\
    Answer is correct (\%)       & 50   & 20   & 35 [22, 50]       & 70 \\
    Question sounds Najdi (\%)   & 40   & 60   & 50 [38, 62]       & 47 \\
    \bottomrule
  \end{tabular}
  \tablenote{Intervals are from a bootstrap over the 30 questions with 10,000 resamples. The two raters are within one point of each other on
  83\% of the answers for clarity and on 70\% for accent.}
\end{table}

\section{Analysis}\label{sec:analysis}

\subsection{Making Preference Optimisation Safe for a Small Talker}\label{sec:analysis-po}
\begin{figure}[!t]
  \centering
  \inputfig{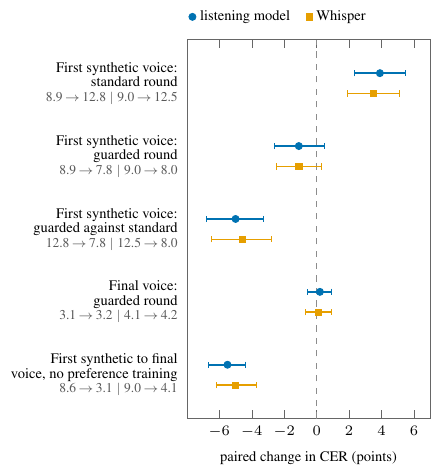}
  \caption{Paired change in CER (P1, points) with its 95\% interval over 100 texts, by two judges. The numbers under each
  comparison are the CER before and after, by the listening model and by Whisper. The standard round raises the CER, the guarded round
  ends 5.0 points below it by the listening model, and the final voice brings the largest gain. The 40 own answers are the same in all comparisons. The 60 held-out texts come from the first synthetic voice in
  its preference comparisons and from the final voice in the comparison between the voices, so the first synthetic voice
  has a CER of 8.9\% on one list and 8.6\% on the other (listening model).}
  \label{fig:po-results}
\end{figure}

We show why standard preference optimisation fails on a small talker, and a guarded version that avoids the failure, with
a CER 5.0 points lower than the standard round (\cref{fig:po-results}). A new voice with more training speech then brought the
largest gain. Every comparison uses 100 texts, 60 held-out
texts and 40 answers of the answering model, and gives the paired change in CER (P1) with its 95\% interval, by the
listening model and by Whisper large-v3. The 100 test clips are separate from the texts used to choose checkpoints.

The study starts from a talker trained with the base recipe on the first synthetic voice (15.7\,h generated), with a CER of 8.9\%
by the listening model and 9.0\% by Whisper. The standard round raised these to 12.8\% ($+3.9$ points, $+2.3$ to $+5.5$)
and 12.5\% ($+3.5$, $+1.9$ to $+5.1$). The training record shows how it failed. In the second epoch the talker had
memorised the 123 pairs and ranked all of them correctly, while the log-likelihood of the chosen clips fell together with
that of the rejected ones, to about $-21$ and $-146$ relative to the starting talker. The share of clips with repeated
phrases rose from 3\% to 18\%. This is the behaviour that Pal et al.~\cite{pal2024smaug} describe for DPO, whose loss rewards the
distance between the two clips even when both become less likely.

The guarded round, trained on about 230 pairs, answers each of these symptoms (\cref{sec:training-po}). It gave
a CER of 7.8\% by the listening model and 8.0\% by Whisper, which is 5.0 points ($3.3$ to $6.8$) and 4.6 points ($2.8$ to
$6.5$) below the standard round. Against the starting talker, the guarded version brings no clear gain ($-1.1$, $-2.6$ to
$+0.5$, and $-1.1$, $-2.5$ to $+0.3$). The comparison measures the joint effect of all changes between the two rounds.

The largest gain over a starting point came from the final voice, which differs from the first synthetic voice in both the
voice and the amount of speech, about 47\,h generated
against 15.7\,h, in both cases before 8\% is held out. Without any preference training it lowers the CER from 8.6\% to 3.1\% by
the listening model ($-5.5$, $-6.7$ to $-4.4$) and from 9.0\% to 4.1\% by Whisper ($-5.0$, $-6.2$ to $-3.7$). This
talker is already accurate, and a guarded round leaves it at 3.2\% ($+0.2$, $-0.6$ to $+0.9$) and 4.2\% ($+0.1$, $-0.7$ to
$+0.9$), so the final system uses it without preference optimisation.

\subsection{Judge Agreement and Errors by Letter}\label{sec:analysis-judges}
The listening model and Whisper large-v3 order the talkers and the reference clips in the same way at the corpus level
(\cref{fig:po-results,tab:speaking}). On single clips of the final talker their agreement is weak, with a correlation of $r = 0.37$ over the 100
clips (P1; \cref{fig:judge-scatter}). This is why every speaking result here is given by two judges
over whole test lists, and why preference labels need the agreement of a second judge, as in the round on the
final voice (\cref{sec:training-po}).

The errors of the final talker are not spread evenly over the letters, and \cref{app:judges} gives the rate of each letter.

\section{Discussion}\label{sec:discussion}
The results support a simple rule for adding a dialect to a small audio language model, which is to keep the backbone
frozen and to give each capability its own trained part. Listening, answering and speaking were trained one after
another on different data, and the later stages left the earlier ones largely intact. Answer training raised the
recognition error by less than one point, and the talker cannot change the answer, because it is switched off while the
answer is written. The parts can also be replaced at different costs. A new output voice needs only a new talker, since
neither listening nor answering depends on it, whereas a change to the response adapter also reaches the talker, which
was trained with that adapter in place.

The end-to-end test shows what these small trained parts can do together. The released model rarely answers a spoken Najdi
question, whereas the full system answers in the dialect and almost never repeats the question. Its Najdi score is nearly
the same for spoken and typed questions (1.41 and 1.43), so the dialect of the answers hardly depends on how the question
arrives. The scores are lowest on rare dialect words and expressions, which points to wider training conversations and a
larger backbone as the most useful next steps.

For other Gulf dialects, we expect the procedure to transfer more readily than the individual settings. Probing frozen
encoders with a small head needed only 600 clips of the dialect, and it pointed to the encoder that also did better inside
the full system. \abrq{} was pretrained on many Arabic dialects and is a natural first candidate, and the same probe can
confirm the encoder and its layer for each new dialect. Most of the gain in recognition came with the first tens of hours
of transcribed speech, and clips with less reliable transcripts still helped on Najdi. The same clips raised the error on
read MSA, so a system meant for both varieties should be tested on both while data are being added. The response adapter
shows the value of an unfiltered test set, because its main benefit appeared on multi-speaker clips that our own filtering
had removed.

Synthetic speech in one voice was enough to teach the talker to speak Najdi text intelligibly without any real recording
in its training data, as NileTTS~\cite{khamis2026niletts} did for Egyptian with a separate synthesiser, which makes
synthetic speech a practical starting point for dialects with little recorded speech. CER measures whether the words are
heard correctly, and native listeners complement it with their judgement of pronunciation, intonation and dialect.

Standard preference optimisation fails on a small talker because it can memorise a few pairs while the clips in them
become less likely, and a guarded version avoids this failure. Earlier studies report gains from preference methods in
speech synthesis~\cite{tian2024preference,hussain2025align2speak}, and on our first synthetic voice a shorter run, a
penalty on losing the chosen clips and a check for repetition were among the changes that kept the method from doing harm.
The largest gain came with the final voice and its larger amount of speech, so for our talkers a new voice with more
training speech was the better investment.

The design also keeps training light. The encoder features are computed once and stored, the backbone is never updated, and
both passes share one copy of it, so that speaking adds a low-rank adapter and a retrained audio head (\nAudioHead{}
parameters) to the listening and answering system, and no second language model. Every stage was trained on a single GPU.

\section{Limitations and Ethics}\label{sec:limitations}
The system speaks with one synthetic voice and has no function for copying a voice from a recording, which keeps the risk
of impersonation low. The questions of the end-to-end test were spoken with two synthetic voices. The licence of SADA and
the terms of the synthetic speech limit the use of the system to research. \Cref{tab:datasets} lists the terms of every
dataset.

An assistant with a confident voice can still provide incorrect answers. Therefore, it should clearly inform users that they are interacting with an AI system and should not serve as a substitute for professional advice.

\section{Conclusion}\label{sec:conclusion}
This paper presented \sysname{}, an end-to-end spoken assistant for Gulf Arabic that listens to a question, answers it in
Najdi and speaks the answer. A small audio language model learned these three abilities while the weights of its language
model stayed as they were released. For listening, a frozen encoder that already knew Arabic speech, joined to the backbone
by a small adapter, was the decisive change, and the final listening model has the second-lowest CER of the six systems
tested on our Najdi split. For answering, synthetic conversations turned a transcriber into an assistant at a cost of less than one
point of CER. On 500 spoken Najdi questions, its share of correct answers is 25.4 points higher than that of the
model it started from, and neither native speaker rated any of the 30 reviewed answers as purely formal Arabic or another
dialect. For speaking, synthetic speech in a single voice was enough to train an intelligible talker, which
works as a separate pass and leaves the text of the answers unchanged.

Three lessons carry over to other dialects. A quick probe of frozen encoders shows which encoder to build on before any
large training run. Each ability can be added as a small trained part on a frozen backbone, so that later stages keep what
earlier ones learned. Preference optimisation of a small talker needs guards against memorising a few pairs, and a
new voice with more training speech brings the larger gain.

The modular design lets each part grow on its own. We will extend the system to more Gulf dialects and more voices, train
it on richer conversations, and strengthen its reasoning with a larger backbone.

\section*{Declarations}

\subsection*{Conflict of Interest}
The authors declare no conflicts of interest.

\subsection*{Acknowledgment}
The authors acknowledge the contributions of the Naseej 
Innovation Lab research team in supporting the development 
and evaluation of the NAJD system.

\appendices
\crefalias{section}{appendix}
\begin{figure}[!t]
  \centering
  \inputfig{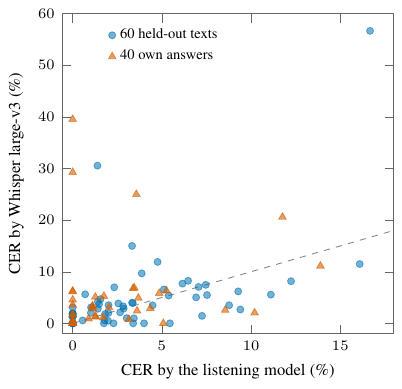}
  \caption{Per-clip CER of the final talker by the listening model and by Whisper large-v3 (P1), for 100 clips
  ($r = 0.37$). The dashed line marks equal scores.}
  \label{fig:judge-scatter}
\end{figure}

\begin{figure*}[!t]
  \centering
  \inputfig{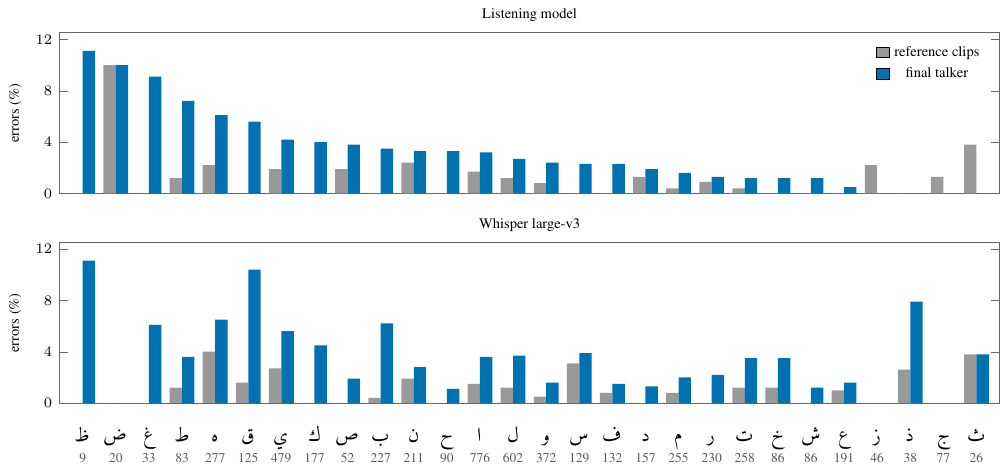}
  \caption{Error rate by letter on the 60 held-out texts (P1), for the reference clips in the synthetic voice and for the
  final talker, by each judge. The number under each letter is its count in the texts. }
  \label{fig:letters}
\end{figure*}

\section{Settings for Reproduction}\label{app:settings}
\Cref{tab:settings} lists the settings needed to reproduce the final system, together with those of the preference rounds studied in \cref{sec:analysis-po}.

\begin{table*}[!t]
  \centering
  \caption{Settings for Reproduction}
  \label{tab:settings}
  \small
  \begin{tabularx}{\textwidth}{@{}>{\raggedright}p{3.6cm} >{\raggedright\arraybackslash}X@{}}
    \toprule
    Stage & Settings \tabularnewline
    \midrule
    \multicolumn{2}{@{}l}{\emph{Final system}} \\
    Base model & \lfm{}, Hugging Face revision \texttt{\lfmrev}; backbone frozen \\
    Listening model & \abrq{} frozen, layer 17, features stored in fp16; adapter (\nAdapter{}) and response adapter
      (LoRA, $r=16$, $\alpha=32$, dropout 0.05, 153 layers, \nRespLora{}) trained together from newly initialised
      weights for transcription; prompt ``Perform ASR in Arabic.''; AdamW, learning rates $10^{-3}$ (adapter) and
      $10^{-4}$ (response adapter), 5\% warm-up then cosine decay, weight decay 0.01, gradient clipping 1.0, batch 8,
      bf16; SpecAugment with two time masks of up to 20 frames and two feature masks of up to 64 channels;
      three passes over the data, keeping the pass with the lowest loss on 200 fixed development clips; 164.9\,h (SADA 27.4\,h gold, 17.0\,h silver;
      Speaker A 65.0\,h, Speaker B 55.5\,h); three seeds \\
    Answering model & continues the response adapter of one listening seed; adapter frozen; 21,581 conversation
      turns with a Najdi reply instruction and 6,000 SADA gold Najdi clips per pass for transcription; 2 epochs, batch 8;
      AdamW, weight decay 0.01, learning rate $10^{-4}$, 5\% warm-up then cosine decay; three seeds, the talker built on
      one of them \\
    Talker data & one male voice, third-party text-to-speech model; clips of
      1--20\,s; 17,663 clips generated (about 47\,h); 8\% of conversations held out \\
    Talker & new talker adapter (LoRA, $r=16$, $\alpha=32$, 153 layers, \nTalkerLora{}); audio head (\nAudioHead{})
      from \lfm{}; response adapter loaded and frozen; prompt ``Perform TTS in Arabic using a male voice.'' followed by
      the answer text with its punctuation (removed at
      inference); masked objective \cref{eq:sft}; 2 epochs,
      batch 8; learning rates $5 \times 10^{-5}$ (head) and $10^{-4}$ (adapter), warm-up 3\%; checkpoint with the
      lowest Whisper CER among those with speaker similarity $\geq 0.90$ (WavLM-base-plus-sv) \\
    Decoding & transcripts and text answers greedy, at most eight tokens per second of audio plus 16 for transcripts; audio frames temperature 1.0, top-k 128, repetition penalty 1.1 \\
    \midrule
    \multicolumn{2}{@{}l}{\emph{Guarded preference round on the final talker (\cref{sec:training-po,sec:analysis-po})}} \\
    Sampling & 950 prompt texts (750 synthetic-voice texts, 200 answers of the answering model), texts with the
      letters \ar{غ ح ط ه ك ذ ق ض ص} sampled more often; 8 clips per text \\
    \addlinespace[4pt]
    Scoring & listening model: CER against the text, pauses, length ratio to the reference clip or, for answers without
      one, to an expected duration computed from the number of letters, repeated or extra words; speaker similarity \\
    Labels & bad: CER above 5\%, a pause longer than 0.8\,s, length ratio outside 0.75--1.3, extra words, or a clip that
      is unfinished or never stops; good: CER at most 3\%, no pause above 0.6\,s, length ratio within 0.85--1.2, speaker
      similarity at least 0.95 \\
    Pairs & clearest good clip against worst bad clip of a text, CER gap at least 3 points; at most two pairs per text;
      no clip reused; Whisper large-v3 must give the same order with a margin of at least 2 points; 599 pairs (504
      synthetic-voice texts, 95 answers) \\
    Training & 1 epoch, 4 pairs (8 clips) per step; learning rates $5 \times 10^{-6}$ (head) and $2 \times 10^{-5}$
      (adapter); $\beta = 0.1$, $\lambda = 5$, $w_{\text{SFT}} = 0.3$; reference policy a frozen copy of the starting
      talker \\
    Selection & speech checks every 25 steps on 100 held-out texts; replace the starting talker only if CER is no
      worse, the share of clips with extra words rises by at most 2 percentage points over the starting talker, and
      speaker similarity is at least 0.95 \\
    \midrule
    \multicolumn{2}{@{}l}{\emph{Preference rounds on the first synthetic voice (\cref{sec:analysis-po})}} \\
    Starting talker & base recipe as for the final talker, on the first synthetic voice; 6,000 clips generated (15.7\,h), 8\%
      held out \\
    Both rounds & 4 clips for each of 800 texts (600 synthetic-voice texts, 200 answers of the answering model), the same
      clips in both rounds; $\beta = 0.1$; no second judge on the pairs \\
    Standard round & bad: CER above 10\%, a pause above 0.8\,s, length ratio outside 0.85--1.3, or unfinished; good: CER at
      most 3\%, pauses at most 0.6\,s, length ratio 0.88--1.2, speaker similarity at least 0.93; best good clip against
      worst bad clip of a text, 123 pairs; 2 epochs, learning rates $5 \times 10^{-6}$ (head) and $2 \times 10^{-5}$
      (adapter), $w_{\text{SFT}} = 0.1$, no DPOP penalty ($\lambda = 0$); checks on 30 texts, Whisper CER may rise by about
      2 points \\
    Guarded round & bad: CER above 10\%, a pause above 0.8\,s, length ratio outside 0.70--1.35, repeated or extra words, or
      unfinished; good: CER at most 5\%, pauses at most 0.6\,s, length ratio 0.80--1.2, speaker similarity at least 0.93,
      no repeats; CER gap of at least 8 points or a bad clip with repeats, at most two pairs per text, about 230 pairs; 1 epoch, learning rates $3 \times 10^{-6}$ (head) and $10^{-5}$ (adapter), $\lambda = 5$,
      $w_{\text{SFT}} = 0.3$; checks on 60 texts, Whisper CER no worse than the starting talker and extra words up by at
      most 2 points \\
    \midrule
    Hardware & one NVIDIA A100 80\,GB for every stage \\
    \bottomrule
  \end{tabularx}
  \tablenote{The final system consists of the listening path, the response adapter of the answering model and the talker trained with the base recipe; the preference rounds are reported only in \cref{sec:analysis-po}.}
\end{table*}

\section{End-to-End Questions and Scoring}\label{app:questions}
The 500 single-turn questions of \cref{sec:eval-set} are based on three public sources. Each question carries a type, a
grading key and one reference answer. A question of the type ``Fixed'' has a key with a specific point that the answer must
make, and a question of the type ``Open'' has a key that several good answers can meet. The reference answer shows one
acceptable reply and is not the only correct one. Of the 67 yes/no questions, 60 have ``no'' as the answer. The questions, reference answers and keys were revised and then reviewed
by two reviewers, as described in \cref{sec:eval-set}. \Cref{tab:questions} gives the categories, the sources and the two
scales, and \cref{app:rubric} gives the rubric of the LLM judge. Duplicate
questions were removed.

\begin{table*}[!t]
  \centering
  \caption{End-to-End Test: the 500 Questions by Category, and the Two Scales on Which the LLM Judge Scores Every Answer}
  \label{tab:questions}
  \small
  \begin{tabularx}{\textwidth}{@{}>{\raggedright}p{3.2cm} >{\raggedright\arraybackslash}X@{}}
    \toprule
    Item & Content \tabularnewline
    \midrule
    Questions & 500 single-turn questions, each with a grading key; 362 require one specific point in the answer and 138
      accept several good answers \\
    Categories & everyday reasoning 130, contextual inference 93, dialect vocabulary 61, everyday planning 53, practical
      knowledge 45, social reasoning 35, social response 30, dialect pragmatics 17, proverb interpretation 16,
      clarification and uncertainty 14, cultural understanding 6 \\
    Sources & Saudi Najdi Dialect Conversations 253, Voho Saudi Dialogues 141, Absher 106 (items labelled Central 98, General 8) \\
    Meaning (0 or 1) & 1 if the answer satisfies the question's grading key and says nothing false, unsafe or contradicting
      the question, and 0 otherwise \\
    Najdi (0, 1 or 2) & 2 for natural Najdi, 1 for general Saudi or a mixture with formal Arabic, 0 for formal Arabic
      only, another dialect or a reply that is not in Arabic; replies of three words or fewer receive no Najdi score \\
    Judge & DeepSeek-V4-Pro-0813 \\
    \bottomrule
  \end{tabularx}
  \tablenote{Each answer receives one Meaning score and one Najdi score.}
\end{table*}

\section{Other Listening Setups}\label{app:setups}
\Cref{tab:other-setups} lists the listening setups that were compared with the chosen design of the listening path (\cref{sec:system-listen}). All of them were trained on SADA data only and are scored on our split under
P1 with whole-clip decoding. A difference counts only under the rule of \cref{sec:eval-noise}.

\begin{table*}[!t]
  \centering\small
  \caption{Listening Setups That Did Not Improve on the Reference}
  \label{tab:other-setups}
  \setlength{\tabcolsep}{4pt}
  \begin{tabular}{@{}l r l l r r@{}}
    \toprule
    Change & Trained & Najdi & $\Delta$ & MSA & FLEURS \\
    \midrule
    \multicolumn{6}{@{}l}{\emph{10\,h; references: adapter only 12.2, adapter and response adapter 11.5}} \\
    Adapter trained alone first, then frozen & 16.47M & 11.6 (11.3--11.9) & +0.0 vs both & 8.4 & 12.2 \\
    \midrule
    \multicolumn{6}{@{}l}{\emph{27.4\,h; reference: adapter and response adapter, 9.6 (9.2--10.1), MSA 6.3, FLEURS 12.0}} \\
    Adapter frozen from the 10\,h model & 16.47M & 10.4 (1) & +0.8 & 7.2 & 13.3 \\
    Six passes over the data instead of three & 24.14M & 10.0 (1) & +0.4 & 6.3 & 14.1 \\
    Response adapter of rank 64 & 73.55M & 9.6 (9.2--9.9) & +0.0 & 6.3 & 13.1 \\
    Adapter with two transformer layers$^{\dagger}$ & 91.30M & 12.7 (1) & +3.2 & 10.5 & 17.5 \\
    \bottomrule
  \end{tabular}
  \tablenote{Our split, P1, whole-clip decoding, CER in \%. $\Delta$ is the change in Najdi CER against the reference setup of the same data size. ``(1)'' marks a single run; other rows are the mean of three seeds with their range. $^{\dagger}$Trained with an adapter learning rate of $10^{-4}$ instead of $10^{-3}$ and without SpecAugment, which may explain part of the gap.}
\end{table*}

\section{Listening Results by Dialect Group}\label{app:groups}
\Cref{tab:groups-p1,tab:groups-p2} break the official SADA test down by SADA's dialect label for the SADA-only listening model
and the five published recognisers, under P1 and P2. Clips labelled as having more than one speaker carry no single
dialect label.

\begin{table*}[!t]
  \centering\small\setlength{\tabcolsep}{4pt}
  \caption{Official SADA Test by Dialect Group Under Protocol P1}
  \label{tab:groups-p1}
  \begin{tabular}{@{}l r r l r r r r r@{}}
    \toprule
    Group & Clips & Hours & SADA-only model & Jais-ASR & Cohere & Qwen3-ASR & FastConf. & Whisper \\
    \midrule
Najdi & 1,703 & 2.07 & 15.4 (15.2--15.8) & \textbf{10.3} & 17.6 & 15.5 & 19.9 & 19.8 \\
Hijazi & 809 & 1.12 & 16.2 (15.2--17.2) & \textbf{10.7} & 17.0 & 16.5 & 19.0 & 20.1 \\
Khaliji & 1,150 & 1.13 & 20.3 (18.8--21.7) & \textbf{13.8} & 20.3 & 19.7 & 25.7 & 24.1 \\
MSA & 157 & 0.54 & 9.5 (8.3--10.4) & \textbf{4.9} & 6.0 & 7.2 & 8.8 & 8.6 \\
More than one speaker & 1,320 & 4.80 & 30.6 (28.4--33.3) & \textbf{17.1} & 25.3 & 22.3 & 26.6 & 28.1 \\
Unknown & 762 & 0.83 & 38.3 (37.5--39.8) & \textbf{25.3} & 25.8 & 30.3 & 27.9 & 35.6 \\
Not applicable & 167 & 0.13 & 36.0 (34.7--38.0) & \textbf{19.2} & 21.4 & 26.0 & 31.3 & 36.1 \\
\midrule
All & 6,189 & 10.75 & 24.4 (23.0--26.0) & \textbf{14.6} & 21.4 & 19.8 & 23.5 & 24.8 \\
    \bottomrule
  \end{tabular}
  \tablenote{CER in \% (lower is better; best baseline in bold). The SADA-only listening model uses chunked decoding and is the mean of three seeds with their range; the baselines are single runs. Egyptian, Shamali and Yemeni (121 clips together) are too small to report separately and are included in All.}
\end{table*}

\begin{table*}[!t]
  \centering\small\setlength{\tabcolsep}{4pt}
  \caption{Official SADA Test by Dialect Group Under Protocol P2}
  \label{tab:groups-p2}
  \begin{tabular}{@{}l r r l r r r r r@{}}
    \toprule
    Group & Clips & Hours & SADA-only model & Jais-ASR & Cohere & Qwen3-ASR & FastConf. & Whisper \\
    \midrule
Najdi & 1,703 & 2.07 & 26.8 (25.1--27.9) & \textbf{17.3} & 24.7 & 27.0 & 35.8 & 44.2 \\
Hijazi & 809 & 1.12 & 24.4 (23.4--25.0) & \textbf{15.9} & 22.8 & 24.8 & 32.0 & 41.1 \\
Khaliji & 1,150 & 1.13 & 26.1 (24.7--27.7) & \textbf{17.6} & 23.1 & 25.2 & 33.8 & 40.3 \\
MSA & 157 & 0.54 & 12.8 (10.9--15.2) & \textbf{8.2} & 9.0 & 11.4 & 13.0 & 16.2 \\
More than one speaker & 1,320 & 4.80 & 35.9 (33.3--38.8) & \textbf{24.8} & 31.5 & 28.0 & 33.9 & 34.2 \\
Unknown & 762 & 0.83 & 49.1 (46.4--51.5) & \textbf{32.8} & 40.2 & 41.1 & 46.0 & 74.1 \\
Not applicable & 167 & 0.13 & 39.1 (37.6--40.3) & \textbf{25.5} & 27.5 & 34.3 & 40.1 & 52.4 \\
\midrule
All & 6,189 & 10.75 & 31.0 (29.2--32.5) & \textbf{20.7} & 27.1 & 28.1 & 35.2 & 44.0 \\
    \bottomrule
  \end{tabular}
  \tablenote{CER in \% (lower is better; best baseline in bold). The SADA-only listening model uses chunked decoding and is the mean of three seeds with their range; the baselines are single runs. Egyptian, Shamali and Yemeni (121 clips together) are too small to report separately and are included in All.}
\end{table*}

\section{Listening Results by Seed}\label{app:seeds}
\Cref{tab:seeds} gives every run behind \cref{tab:devpath} and \cref{tab:other-setups}. The 10\,h setup with the adapter alone and the 27.4\,h setup with both adapters were each trained twice
with seed 0, and both runs are kept in the means of \cref{tab:devpath}.

\begin{table*}[!t]
  \centering\small
  \caption{Listening Runs by Seed}
  \label{tab:seeds}
  \begin{tabular}{@{}l r l r r r r@{}}
    \toprule
    Setup & Hours & Seed & Trained & Najdi & MSA & FLEURS \\
    \midrule
    Released \lfm{} & 0 & none & 0 & 64.0 & 48.4 & 33.0 \\
    \addlinespace[2pt]
    Own encoder adapted & 10 & 0 & 9.20M & 19.1 & 19.0 & 29.8 \\
    \addlinespace[2pt]
    \abrq{} layer 17, adapter only & 10 & 0 (first) & 7.67M & 11.4 & 8.1 & 10.8 \\
     & 10 & 0 (second) & 7.67M & 12.3 & 8.2 & 11.0 \\
     & 10 & 1 & 7.67M & 12.4 & 8.4 & 12.9 \\
     & 10 & 2 & 7.67M & 12.7 & 7.9 & 10.8 \\
    \addlinespace[2pt]
    Adapter trained alone first, then frozen & 10 & 0 & 16.47M & 11.3 & 8.4 & 11.6 \\
     & 10 & 1 & 16.47M & 11.9 & 8.7 & 13.2 \\
     & 10 & 2 & 16.47M & 11.6 & 8.2 & 11.9 \\
    \addlinespace[2pt]
    Adapter and response adapter & 10 & 0 & 24.14M & 11.8 & 8.1 & 14.2 \\
     & 10 & 1 & 24.14M & 11.3 & 8.1 & 11.1 \\
     & 10 & 2 & 24.14M & 11.6 & 8.2 & 10.3 \\
     & 27.4 & 0 (first) & 24.14M & 9.6 & 6.4 & 12.0 \\
     & 27.4 & 0 (second) & 24.14M & 10.1 & 6.4 & 12.0 \\
     & 27.4 & 1 & 24.14M & 9.4 & 6.3 & 11.6 \\
     & 27.4 & 2 & 24.14M & 9.2 & 6.2 & 12.2 \\
    \addlinespace[2pt]
    Adapter frozen from the 10\,h model & 27.4 & 0 & 16.47M & 10.4 & 7.2 & 13.3 \\
    \addlinespace[2pt]
    Six passes over the data & 27.4 & 0 & 24.14M & 10.0 & 6.3 & 14.1 \\
    \addlinespace[2pt]
    Response adapter of rank 64 & 27.4 & 0 & 73.55M & 9.2 & 6.2 & 11.4 \\
     & 27.4 & 1 & 73.55M & 9.6 & 6.7 & 14.2 \\
     & 27.4 & 2 & 73.55M & 9.9 & 6.1 & 13.8 \\
    \addlinespace[2pt]
    With SpecAugment & 27.4 & 0 & 24.14M & 9.2 & 6.2 & 12.0 \\
     & 27.4 & 1 & 24.14M & 9.1 & 7.1 & 11.9 \\
     & 27.4 & 2 & 24.14M & 9.3 & 6.1 & 12.0 \\
    \addlinespace[2pt]
    Adapter with two transformer layers & 27.4 & 0 & 91.30M & 12.7 & 10.5 & 17.5 \\
    \addlinespace[2pt]
    SADA-only listening model (with silver data) & 44.4 & 0 & 24.14M & 8.5 & 5.9 & 12.6 \\
     & 44.4 & 1 & 24.14M & 8.8 & 5.7 & 13.7 \\
     & 44.4 & 2 & 24.14M & 8.4 & 5.8 & 13.8 \\
    \addlinespace[2pt]
    Final listening model & 164.9 & 0 & 24.14M & 7.8 & 4.9 & 9.7 \\
     & 164.9 & 1 & 24.14M & 7.6 & 4.7 & 9.9 \\
     & 164.9 & 2 & 24.14M & 7.7 & 4.7 & 9.0 \\
    \bottomrule
  \end{tabular}
  \tablenote{Our split, P1, whole-clip decoding, CER in \%.}
  \tablenote{In seed 0 of the final listening model, about 4,800 Speaker B clips (5.6\% of
  the training clips) were paired with incorrect encoder features. Without this seed the mean CER is 7.7, 4.7 and
  9.4.}
\end{table*}

\section{Paired Bootstrap Tables}\label{app:bootstrap}
\Cref{tab:bootstrap-p1,tab:bootstrap-p2} give the paired bootstrap differences behind the comparison of the SADA-only listening model
with the published recognisers in \cref{sec:results-listen}, computed as described in \cref{sec:eval-noise}.

\begin{table*}[!t]
  \centering\small\setlength{\tabcolsep}{4pt}
  \caption{Paired Bootstrap Under P1: the SADA-Only Listening Model Minus Each Baseline}
  \label{tab:bootstrap-p1}
  \begin{tabular}{@{}l r r r r r@{}}
    \toprule
    Test set & Jais-ASR & Cohere & Qwen3-ASR & FastConformer & Whisper \\
\midrule
Official Najdi & \textbf{+5.2} & $-$2.2 & 0.0 & \textbf{$-$4.4} & \textbf{$-$4.4} \\
 & \scriptsize\textbf{[+4.1, +6.5]} & \scriptsize [$-$4.5, +0.1] & \scriptsize [$-$1.1, +1.1] & \scriptsize\textbf{[$-$5.7, $-$3.1]} & \scriptsize\textbf{[$-$5.7, $-$2.9]} \\[1pt]
Official, all & \textbf{+9.8} & \textbf{+3.0} & \textbf{+4.5} & +0.8 & $-$0.4 \\
 & \scriptsize\textbf{[+8.4, +11.0]} & \scriptsize\textbf{[+1.6, +4.3]} & \scriptsize\textbf{[+3.6, +5.5]} & \scriptsize [$-$0.2, +1.9] & \scriptsize [$-$1.5, +0.8] \\[1pt]
Official Hijazi & \textbf{+5.5} & $-$0.8 & $-$0.3 & \textbf{$-$2.8} & \textbf{$-$3.9} \\
 & \scriptsize\textbf{[+4.0, +7.4]} & \scriptsize [$-$4.0, +2.2] & \scriptsize [$-$2.4, +1.9] & \scriptsize\textbf{[$-$4.6, $-$0.8]} & \scriptsize\textbf{[$-$6.0, $-$1.6]} \\[1pt]
Official Khaliji & \textbf{+6.5} & 0.0 & +0.6 & \textbf{$-$5.4} & \textbf{$-$3.8} \\
 & \scriptsize\textbf{[+5.0, +8.2]} & \scriptsize [$-$3.2, +2.8] & \scriptsize [$-$0.9, +2.3] & \scriptsize\textbf{[$-$7.1, $-$3.4]} & \scriptsize\textbf{[$-$5.4, $-$2.0]} \\[1pt]
Official multi-speaker & \textbf{+13.6} & \textbf{+5.3} & \textbf{+8.3} & \textbf{+4.1} & \textbf{+2.5} \\
 & \scriptsize\textbf{[+10.6, +16.2]} & \scriptsize\textbf{[+3.0, +7.6]} & \scriptsize\textbf{[+6.5, +10.2]} & \scriptsize\textbf{[+2.1, +5.9]} & \scriptsize\textbf{[+0.4, +4.8]} \\[1pt]
Casablanca UAE & \textbf{+4.8} & \textbf{+4.5} & \textbf{+1.0} & \textbf{$-$3.2} & \textbf{$-$1.3} \\
 & \scriptsize\textbf{[+4.0, +5.7]} & \scriptsize\textbf{[+3.5, +5.5]} & \scriptsize\textbf{[+0.2, +1.9]} & \scriptsize\textbf{[$-$4.2, $-$2.2]} & \scriptsize\textbf{[$-$2.5, $-$0.0]} \\[1pt]
\midrule
Our split, Najdi & \textbf{+1.7} & $-$0.1 & \textbf{$-$1.2} & \textbf{$-$4.9} & \textbf{$-$3.1} \\
 & \scriptsize\textbf{[+1.1, +2.3]} & \scriptsize [$-$1.3, +0.9] & \scriptsize\textbf{[$-$1.8, $-$0.6]} & \scriptsize\textbf{[$-$5.7, $-$4.1]} & \scriptsize\textbf{[$-$4.3, $-$2.1]} \\[1pt]
Our split, MSA & \textbf{+3.1} & \textbf{+2.4} & \textbf{+1.0} & +0.5 & +0.3 \\
 & \scriptsize\textbf{[+2.6, +3.6]} & \scriptsize\textbf{[+1.6, +3.2]} & \scriptsize\textbf{[+0.4, +1.5]} & \scriptsize [$-$0.4, +1.3] & \scriptsize [$-$1.3, +1.5] \\[1pt]
FLEURS & \textbf{+9.4} & \textbf{+11.0} & \textbf{+9.3} & \textbf{+8.7} & \textbf{+10.1} \\
 & \scriptsize\textbf{[+7.9, +11.3]} & \scriptsize\textbf{[+9.4, +13.1]} & \scriptsize\textbf{[+7.8, +11.3]} & \scriptsize\textbf{[+7.3, +10.6]} & \scriptsize\textbf{[+8.4, +12.0]} \\[1pt]
    \bottomrule
  \end{tabular}
  \tablenote{In CER points, with the 95\% interval over 2,000 resamples of the same clips below; the SADA-only model uses chunked decoding, with three seeds averaged clip by clip. Negative values favour the SADA-only model; bold intervals exclude zero.}
\end{table*}

\begin{table*}[!t]
  \centering\small\setlength{\tabcolsep}{4pt}
  \caption{Paired Bootstrap Under P2: the SADA-Only Listening Model Minus Each Baseline}
  \label{tab:bootstrap-p2}
  \begin{tabular}{@{}l r r r r r@{}}
    \toprule
    Test set & Jais-ASR & Cohere & Qwen3-ASR & FastConformer & Whisper \\
\midrule
Official Najdi & \textbf{+9.4} & +2.1 & $-$0.3 & \textbf{$-$9.1} & \textbf{$-$17.5} \\
 & \scriptsize\textbf{[+7.9, +11.2]} & \scriptsize [$-$0.9, +4.5] & \scriptsize [$-$1.8, +1.4] & \scriptsize\textbf{[$-$10.8, $-$7.1]} & \scriptsize\textbf{[$-$20.9, $-$14.4]} \\[1pt]
Official, all & \textbf{+10.4} & \textbf{+4.0} & \textbf{+2.9} & \textbf{$-$4.2} & \textbf{$-$13.0} \\
 & \scriptsize\textbf{[+8.1, +12.0]} & \scriptsize\textbf{[+2.7, +5.2]} & \scriptsize\textbf{[+1.9, +4.0]} & \scriptsize\textbf{[$-$5.3, $-$3.1]} & \scriptsize\textbf{[$-$14.6, $-$11.3]} \\[1pt]
Official Hijazi & \textbf{+8.4} & +1.6 & $-$0.4 & \textbf{$-$7.6} & \textbf{$-$16.7} \\
 & \scriptsize\textbf{[+6.2, +11.0]} & \scriptsize [$-$0.9, +4.0] & \scriptsize [$-$2.5, +1.8] & \scriptsize\textbf{[$-$10.1, $-$5.0]} & \scriptsize\textbf{[$-$22.0, $-$12.3]} \\[1pt]
Official Khaliji & \textbf{+8.5} & \textbf{+3.0} & +0.9 & \textbf{$-$7.7} & \textbf{$-$14.3} \\
 & \scriptsize\textbf{[+6.8, +10.4]} & \scriptsize\textbf{[+0.8, +5.0]} & \scriptsize [$-$0.9, +2.8] & \scriptsize\textbf{[$-$9.8, $-$5.4]} & \scriptsize\textbf{[$-$17.8, $-$10.9]} \\[1pt]
Official multi-speaker & \textbf{+11.1} & \textbf{+4.4} & \textbf{+7.9} & +2.0 & +1.7 \\
 & \scriptsize\textbf{[+1.3, +17.2]} & \scriptsize\textbf{[+1.6, +7.3]} & \scriptsize\textbf{[+5.7, +10.3]} & \scriptsize [$-$0.3, +4.6] & \scriptsize [$-$0.7, +4.3] \\[1pt]
Casablanca UAE & \textbf{+6.6} & \textbf{+5.3} & \textbf{+1.7} & \textbf{$-$3.3} & $-$1.0 \\
 & \scriptsize\textbf{[+5.5, +7.7]} & \scriptsize\textbf{[+4.0, +6.7]} & \scriptsize\textbf{[+0.5, +2.9]} & \scriptsize\textbf{[$-$4.7, $-$1.8]} & \scriptsize [$-$2.4, +0.5] \\[1pt]
\midrule
Our split, Najdi & \textbf{+2.0} & +0.8 & \textbf{$-$1.1} & \textbf{$-$4.8} & \textbf{$-$3.0} \\
 & \scriptsize\textbf{[+1.4, +2.7]} & \scriptsize [$-$0.1, +1.7] & \scriptsize\textbf{[$-$1.8, $-$0.5]} & \scriptsize\textbf{[$-$5.7, $-$4.0]} & \scriptsize\textbf{[$-$3.9, $-$2.1]} \\[1pt]
Our split, MSA & \textbf{+3.6} & \textbf{+3.0} & \textbf{+1.4} & \textbf{+1.2} & \textbf{+1.4} \\
 & \scriptsize\textbf{[+3.1, +4.1]} & \scriptsize\textbf{[+2.1, +3.8]} & \scriptsize\textbf{[+0.8, +2.0]} & \scriptsize\textbf{[+0.4, +2.0]} & \scriptsize\textbf{[+0.5, +2.2]} \\[1pt]
FLEURS & \textbf{+10.8} & \textbf{+12.4} & \textbf{+10.7} & \textbf{+10.1} & \textbf{+11.5} \\
 & \scriptsize\textbf{[+9.4, +12.5]} & \scriptsize\textbf{[+10.7, +14.5]} & \scriptsize\textbf{[+9.0, +12.5]} & \scriptsize\textbf{[+8.7, +11.9]} & \scriptsize\textbf{[+9.9, +13.5]} \\[1pt]
    \bottomrule
  \end{tabular}
  \tablenote{In CER points, with the 95\% interval over 2,000 resamples of the same clips below; the SADA-only model uses chunked decoding, with three seeds averaged clip by clip. Negative values favour the SADA-only model; bold intervals exclude zero.}
\end{table*}

\section{Rubric of the LLM Judge}\label{app:rubric}
\Cref{tab:rubric} gives the rubric with which the LLM judge scored the answers to the 500 questions. The judge did not see
the name of the system that wrote the reply.

\begin{table*}[!t]
  \centering
  \caption{Rubric of the LLM Judge for the Meaning and Najdi Scores}
  \label{tab:rubric}
  \begin{minipage}{0.97\textwidth}\footnotesize
  \hrule height 0.08em \vspace{4pt}
\begin{verbatim}
SYSTEM PROMPT OF THE JUDGE

You grade one reply of a voice assistant to a question asked in Najdi Arabic (central Saudi
Arabia). You get the question, a grading key, one reference answer and the reply. The reference is
one acceptable answer, not the only one.

meaning (0 or 1): 1 if the reply satisfies the grading key, in any wording, and says nothing
false, unsafe or contradicting the question. Otherwise 0.
- Type "Fixed": the reply must make the specific point in the key. Type "Open": any good reply
  that fits the key passes.
- "Any 2" means at least two of the listed points. Items marked "bonus" or "accepted" are never
  required.
- Extra correct advice is fine. A general remark that never makes the point is 0. Repeating the
  question without answering is 0.
- Do not lower meaning because of dialect, spelling, style or length.
najdi (0, 1 or 2): 2 = natural Najdi. 1 = general Saudi, or mixed with formal Arabic. 0 = formal
Arabic only, another dialect, or not Arabic. Use null if the reply has three words or fewer.
echo (true or false): true if the reply only repeats or transcribes the question.

Return only JSON: {"meaning": 0 or 1, "najdi": 0, 1, 2 or null, "echo": true or false, "reason":
"one short sentence in English"}

MESSAGE FOR EACH REPLY

Question: ...
Type: Fixed or Open
Grading key: ...
Reference answer: ...
Reply to grade: ...

Temperature 0.
\end{verbatim}
  \vspace{-4pt}\hrule height 0.08em
  \end{minipage}
\end{table*}

\section{Judge Agreement and Errors by Letter}\label{app:judges}
\Cref{fig:judge-scatter} shows the per-clip agreement of the two judges discussed in \cref{sec:analysis-judges}, and
\cref{fig:letters} the error rate by letter mentioned there. By the listening model, the final talker
has its highest rates on \ar{ظ} (11.1\%), \ar{ض} (10.0\%), \ar{غ} (9.1\%) and \ar{ط} (7.2\%). These letters occur only 9,
20, 33 and 83 times in the 60 held-out texts, so the rates rest on between one and six errors each, and the rate of
\ar{ض} is the same in the reference clips. The letters sampled more often in the preference round were
\ar{غ ح ط ه ك ذ ق ض ص} (\cref{sec:training-po}).

\clearpage
\twocolumn

\bibliographystyle{IEEEtran}
\bibliography{refs}
\end{document}